\documentclass[journal]{IEEEtran}
\usepackage{algorithmic}
\usepackage{array}
\usepackage[caption=false,font=normalsize,labelfont=sf,textfont=sf]{subfig}
\usepackage{textcomp}
\usepackage{stfloats}
\usepackage{mathtools}
\usepackage{amssymb}
\usepackage{makecell}
\usepackage{url}
\usepackage{verbatim}
\usepackage{xcolor}
\usepackage{graphicx}
\def\BibTeX{{\rm B\kern-.05em{\sc i\kern-.025em b}\kern-.08em
    T\kern-.1667em\lower.7ex\hbox{E}\kern-.125emX}}
\usepackage{balance}
\usepackage{booktabs}
\usepackage{amsmath,amsfonts,amssymb,mathtools}
\usepackage{amsthm}
\usepackage{algorithm}
\usepackage{tabularx}
\usepackage{multirow}
\usepackage{diagbox}
\usepackage{cite}
\theoremstyle{plain}
\newtheorem{lemma}{Lemma}
\newtheorem{theorem}{Theorem}
\newtheorem{proposition}{Proposition}

\theoremstyle{remark}

\begin{document}
\title{\huge Agentic AI over Edge--Cloud Networks: Task-Centric Microservice Orchestration under Communication Constraints}
\author{
	Xinbo Yu,
	Shuhang Zhang,~\IEEEmembership{Member,~IEEE,}
	Hongliang Zhang,~\IEEEmembership{Member,~IEEE,}\\
	and Lingyang Song,~\IEEEmembership{Fellow,~IEEE.}

	\thanks{Part of this work has been accepted by IEEE GLOBECOM 2026.}

	\thanks{
		X. Yu, S. Zhang, and H. Zhang are with the School of Electronics, Peking University, Beijing, China, 100871 (email: yxb2005@stu.pku.edu.cn; shuhangzhang@pku.edu.cn; hongliang.zhang@pku.edu.cn).
	}
	\thanks{
		L. Song is with the School of Electronics, Peking University, Beijing, China, 100871, and also with the School of Electronic and Computer Engineering, Peking University Shenzhen Graduate School, Shenzhen, China, 518055 (email: lingyang.song@pku.edu.cn).
	}
}

\markboth{}%
{}

\maketitle

\begin{abstract}
Agentic artificial intelligence (AI) is reshaping intelligent services from single-step inference into multi-step workflows, where a high-level user intent is decomposed into a series of interdependent service requests. Since these requests differ in latency, computation, and tool-access requirements, edge--cloud cooperation is needed to combine low-latency edge execution for user interaction with cloud-side execution for stronger models and richer tools. However, as each request relies on the outputs and contextual information generated by previous requests, the amount of information to exchange grows throughout the workflow. As a result, orchestrating these dependent requests to edge--cloud interfaces may incur substantial communication overhead due to repeated transfer of accumulated workflow context.
To address this challenge, we propose an edge--cloud cooperative microservice framework for agentic workflows. The framework maps interdependent service requests to heterogeneous edge and cloud microservices, while considering accumulated context transfer via cross-tier communication. Based on this framework, we formulate a reliability-oriented scheduling problem that maximizes end-to-end workflow success probability under latency and energy constraints. To solve it, we develop Agentic Reliability-aware Edge--cloud Scheduling (ARES), which optimizes a lower bound of workflow reliability and transforms the resulting formulation into a mixed-integer linear program~(MILP) that can be solved to global optimality. Experiments show that ARES improves workflow reliability by at least 50\% on average relative to the baseline methods \textcolor{black}{in large-scale instances}, while remaining close to exhaustive search. 
\end{abstract}

\begin{IEEEkeywords}
	Agentic artificial intelligence, edge--cloud computing, workflow scheduling, reliability optimization
\end{IEEEkeywords}

\section{Introduction}

\IEEEPARstart{D}{riven} by large language models (LLMs)~\cite{Xi2025}, emerging agentic applications such as embodied robotics~\cite{Xu2024b}, interactive copilots, and immersive augmented reality/virtual reality (AR/VR)~\cite{Baidya2024} are increasingly built around continuous closed loops of perception, reasoning, and action~\cite{Xu2024c}. This trend reflects the recent paradigm shift towards agentic artificial intelligence (AI)~\cite{AgenticSurvey}, where intelligent systems are evolving from single-step responders into autonomous entities capable of multi-step reasoning~\cite{ReAcT}, tool use~\cite{ToolFormer}, and complex goal completion~\cite{Xu2024}. In such services, a high-level user intent is typically decomposed into multiple interdependent service requests, each corresponding to a workflow step with specific capability requirements. Different service requests in such workflows often exhibit distinct latency, computation, and tool-access requirements. For example, latency-sensitive perception and interaction requests are better supported near users~\cite{Zhang2024}, whereas complex reasoning, long-context processing, and tool-intensive operations often require cloud-side model capacity and resource availability~\cite{Cheng2026}. This heterogeneity makes edge--cloud cooperation critical for supporting agentic services across diverse workflow steps~\cite{Yao2023EdgeCloud}. 

However, the structure of agentic workflows creates a scheduling challenge that is distinct from conventional inference offloading~\cite{Qu2025}. In such workflows, downstream requests inherit data, intermediate context, and execution state from upstream requests~\cite{Pang2025}, so a scheduling decision for service placement affects not only the current request execution but also the amount of context that needs to be transferred after the execution~\cite{Llumnix}. In other words, service placement couples computation assignment with context propagation across the workflow. As inherited information accumulates along the workflow, placing interdependent requests with heterogeneous capability requirements~\cite{Sapkota2026} across edge and cloud interfaces may require increasingly large context migration, which introduces a dynamic communication burden~\cite{Zhang2025}.

To tackle this scheduling challenge, we propose an edge--cloud cooperative microservice framework for agentic workflows. The proposed framework decomposes complex agentic capabilities into dynamically orchestrable microservices distributed across edge and cloud interfaces. We represent the agentic workflow as a directed acyclic graph (DAG) of logical service requests and map each request to a physical microservice instance. This formulation enables modeling of context propagation and cross-tier communication in agentic workflows. Building upon this framework, we formulate a reliability-oriented scheduling problem and develop the Agentic Reliability-aware Edge--cloud Scheduling (ARES) algorithm. By leveraging surrogate reformulation and piecewise linearization techniques, ARES converts the original non-convex optimization problem into a mixed-integer linear program (MILP) and solves the resulting surrogate problem to global optimality.

Recently, initial studies have explored related problems from the perspectives of inference offloading, DAG scheduling, and edge--cloud workflow orchestration. In~\cite{He2024}, the authors studied LLM inference offloading and resource allocation in edge--cloud environments, focusing on how inference tasks should be assigned and supported by communication and computation resources. In~\cite{Li2023}, the authors investigated DAG scheduling in mobile edge computing to optimize the placement of dependent tasks under heterogeneous execution and communication conditions. Furthermore, in~\cite{Zhu2024WorkflowEC}, the authors proposed a learning-based workflow scheduler for edge--cloud environments to improve overall execution efficiency. However, communication constraints in these existing studies are modeled as fixed costs. This static treatment fails to capture the nature of agentic workflows, where the communication payload dynamically evolves with context accumulation. Consequently, applying these conventional approaches to agentic services inherently leads to inaccurate network overhead estimation, failing to effectively trade off latency, energy consumption, and end-to-end workflow reliability.

In this work, we address this problem by developing a communication-constrained edge--cloud orchestration framework tailored to agentic workflows. Instead of treating communication as a fixed cost between dependent tasks, our framework models cross-tier communication payload as a result of accumulated workflow context, including inherited instructions, intermediate reasoning states, and tool-generated artifacts. Based on this design, we study request-level microservice orchestration under latency and energy constraints, where the orchestrator jointly determines the execution sites of service requests, the primary cross-tier context transfer, and the retry-induced state migration. This enables reliability-oriented scheduling to be investigated from a communication-aware perspective, where workflow success probability is optimized together with the communication and resource costs induced by edge--cloud cooperation.

The main contributions of this paper are summarized as follows:
\begin{itemize}
    \item We propose a communication-aware edge--cloud microservice framework for agentic workflows, which maps interdependent service requests to heterogeneous edge and cloud agents while capturing accumulated context propagation.

    \item We formulate a reliability-oriented orchestration problem under latency and energy constraints, and develop ARES to transform the resulting nonlinear problem into a MILP through reliability surrogate optimization and linearization.

    \item We conduct extensive experiments to evaluate the proposed framework and algorithm. The results show that ARES consistently outperforms classical DAG scheduling baselines, and approaches exhaustive-search performance in small-scale cases.
\end{itemize}

The rest of this paper is organized as follows. In Section~II, we present the agentic edge--cloud cooperation framework. Section~III introduces the system model, including the network, latency, and energy models. Section~IV formulates the reliability model and reliability-oriented scheduling problem. Section~V develops the ARES algorithm and analyzes its performance. Section~VI presents the experimental results. Finally, Section~VII concludes this paper.

\section{Agentic Edge--Cloud Cooperative Framework}

\begin{figure}
	\centering
	\leavevmode\vbox to 149.42pt{\vfil\hbox{\includegraphics[width=\linewidth]{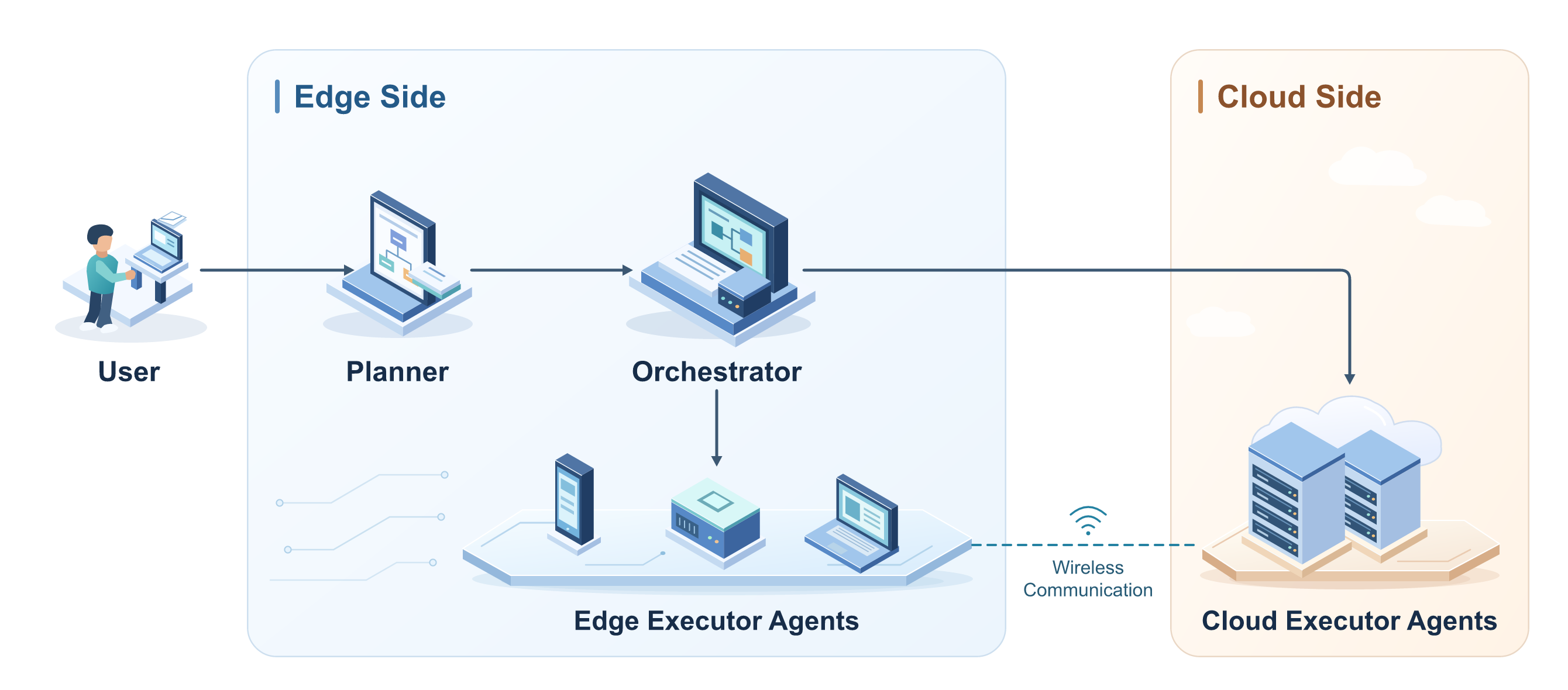}}\vfil}
	\caption{Scenario of agentic AI in the edge--cloud cooperation framework.}
	\label{fig:scenario}
\end{figure}

In this section, we introduce the agentic edge--cloud cooperative framework. To deploy autonomous agentic services across edge and cloud environments~\cite{Zeydan2022}, we consider a cooperative scenario where heterogeneous reasoning and execution capabilities are distributed across edge and cloud interfaces~\cite{Shao2025}, as illustrated in Fig.~\ref{fig:scenario}. Edge agents are deployed close to users to provide low-latency interaction~\cite{Yu2024}, while cloud agents offer stronger model capacity and richer tool support. 

Within this framework, a high-level user intent is decomposed into multiple interdependent service requests. To fulfill these requests, each edge or cloud agent provides one or more executable microservice capabilities, such as visual perception, planning, code generation, or tool invocation. An orchestrator then dynamically schedules the workflow at the request level by matching the specific capability requirements of each request with the available edge and cloud agents. This request-agent mapping mechanism supports the flexible cross-tier execution of agentic workflows, serving as the architectural basis for the communication-aware scheduling model developed in the subsequent sections.

\begin{figure*}
	\centering
	\includegraphics[width=1\textwidth]{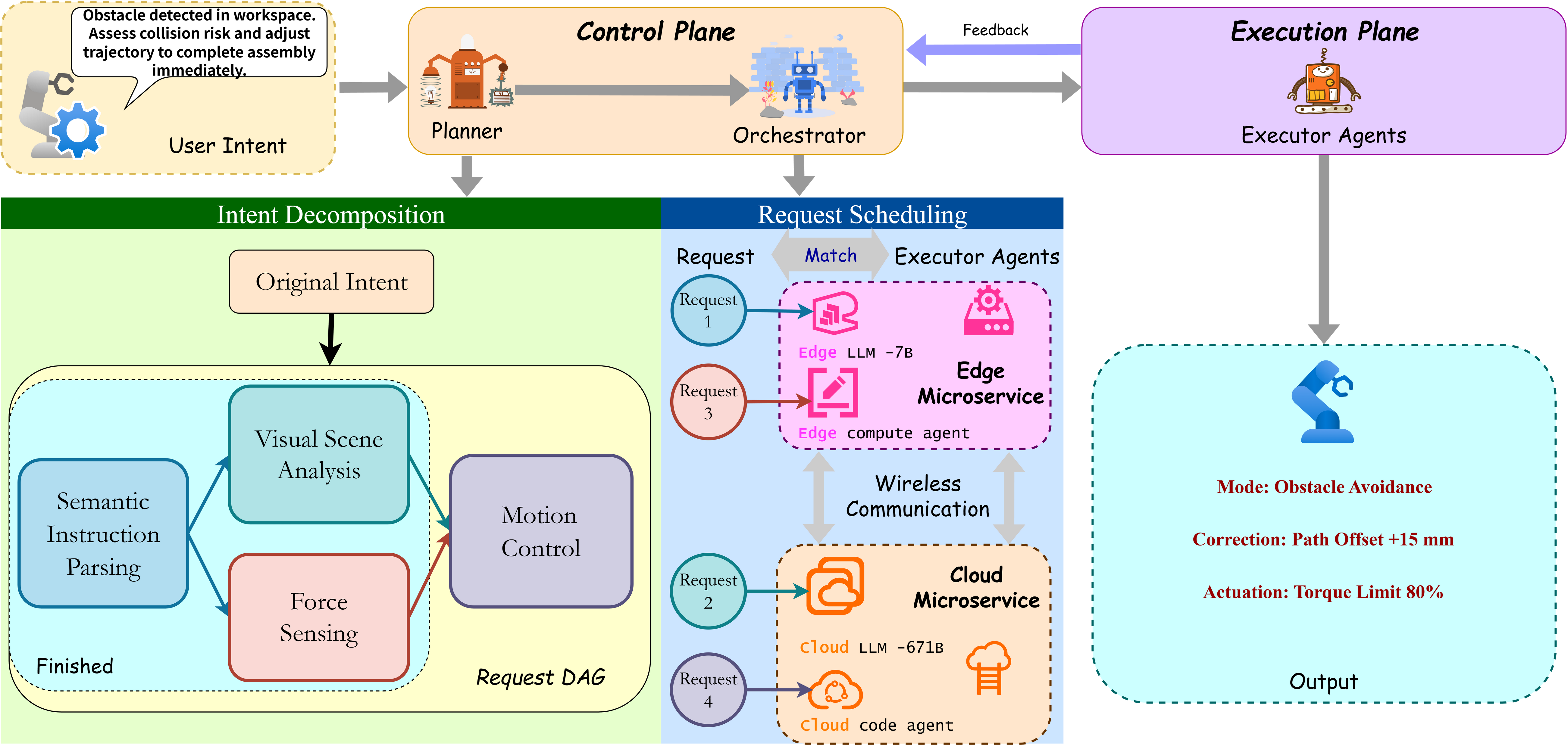}
	\caption{Agentic edge--cloud cooperation framework workflow.}
	\label{fig:workflow}
\end{figure*}

The overall workflow of the proposed framework is illustrated in Fig.~\ref{fig:workflow}. The framework consists of a control plane and an execution plane. The control plane is placed at the edge to maintain close interaction with the user side and to support low-latency orchestration, while the execution plane contains heterogeneous edge and cloud agents that host the distributed agentic microservices. The specific roles and interactions are defined as follows:

\textbf{Planner.} Given a high-level user intent, the planner acts as a service composer. It translates the intent into a dependency-aware DAG. In this graph, each node represents an atomic service request, and the edges encode the data flow dependencies between these requests.

\textbf{Orchestrator.} The orchestrator is in charge of routing the atomic service requests generated by the planner to specific microservice instances. It maintains the global workflow state, including request readiness, artifact locations, and system constraints~\cite{Llumnix}. When scheduling, it (i) identifies ready requests whose prerequisites are met, (ii) selects an optimal microservice instance and its physical execution site by matching capability requirements and service-level objectives to available candidates, and (iii) dispatches requests while arranging necessary prefetching, transformation, or data movement to the target instances.

\textbf{Executor Agents.} Requests are executed by heterogeneous edge or cloud agents deployed as agentic microservices, which encapsulate specific reasoning models and atomic capabilities. Upon receiving a request, an agent runs a local \emph{perception--reasoning--action micro-loop} by materializing inputs and sensing context (\emph{perception}), using its internal model to formulate plans or select tools (\emph{reasoning}), and invoking corresponding atomic services to produce outputs (\emph{action}). The agent then commits artifacts and status back to the orchestrator.

Beyond initial scheduling, the orchestrator supports system resilience through continuous closed-loop monitoring. When a service request violates service-level objectives or produces low-quality outputs, the orchestrator actively intervenes. Mitigation strategies include triggering a local self-correction loop within the microservice or dynamically rebinding the request to an alternative instance, such as migrating a stalled edge request to the cloud~\cite{ServerlessLLM}. This adaptive failover mechanism mitigates the impact of local disruptions and promotes reliable workflow completion under edge-network volatility.

\section{System Model}
\label{sec:system_model}

This section presents the system model for agentic edge--cloud workflows, including stateful request dependencies, latency, and energy consumption.

\begin{table*}[t]
{\color{black}
\centering
  \caption{Main notation.}
  \label{tab:symbols}
  \footnotesize
  \renewcommand{\arraystretch}{1.12}
  \begin{tabularx}{\textwidth}{@{}p{0.24\textwidth}>{\raggedright\arraybackslash}X@{}}
    \toprule
    Symbol & Meaning \\
    \midrule
    $G=(V,E)$ & DAG; $V$ is the set of service requests and $E$ encodes precedence constraints. \\
    $A_{\mathrm{edge}},A_{\mathrm{cloud}}$ & Sets of edge and cloud agents. \\
    $A_i$ & Subset of agents admissible for service request $i$. \\
    $K_i$ & Maximum total attempts, including the primary attempt. \\
    $x_{i,a}^{(k)}$ & Binary assignment of the $k$-th attempt of $i$ to agent $a$. \\
    $z_{ij}^{b\to a}$ & Primary transfer indicator for agents $b$ and $a$ on edge $(i,j)$. \\
    $m_i^{\mathrm{EC},(k)},m_i^{\mathrm{CE},(k)}$ & Edge-to-cloud and cloud-to-edge retry-migration indicators. \\
    $\omega_0,\delta_i$ & Initial global context and incremental output, in tokens. \\
    $D_{ij},D_i^{\mathrm{in}}$ & Predecessor artifact size and reusable input state, in tokens. \\
    $\beta$ & Average number of bits per token. \\
    $L_{b\to a},R_{b\to a}$ & Fixed communication latency and achievable data rate, in s and bits/s. \\
    $C_i,f_a$ & Computation workload and processing throughput, in consistent units. \\
    $P_a^{\mathrm{comp}},P_{b\to a}^{\mathrm{tx}}$ & Computation and transmission power. \\
    $S_i,F_i$ & Start and finish times of service request $i$. \\
    $T_{\mathrm{DAG}},T_{\max}$ & Reserved workflow latency and latency budget. \\
    $E_{\mathrm{tot}},E_{\max}$ & Reserved edge energy and edge-energy budget. \\
    $p_{i,a}$ & Base pass probability of service request $i$ on agent $a$. \\
    $q_{i,a}^{(k)}$ & Approximate conditional pass probability after preceding failures. \\
    $P_i^{\mathrm{succ}},P_{\mathrm{DAG}}$ & Effective service request and workflow success probabilities. \\
    $u_i$ & Cumulative success mass, $u_i=\sum_{k,a}x_{i,a}^{(k)}q_{i,a}^{(k)}$. \\
    $g(u_i),w_i$ & Logarithmic surrogate utility and its piecewise-linear approximation. \\
    $H,\hat u_m,\lambda_{i,m}$ & Number of interpolation intervals, breakpoints, and interpolation weights. \\
    \bottomrule
  \end{tabularx}
}
\end{table*}

\begin{figure}[ht!]
	\centering
	\includegraphics[width=0.45\textwidth]{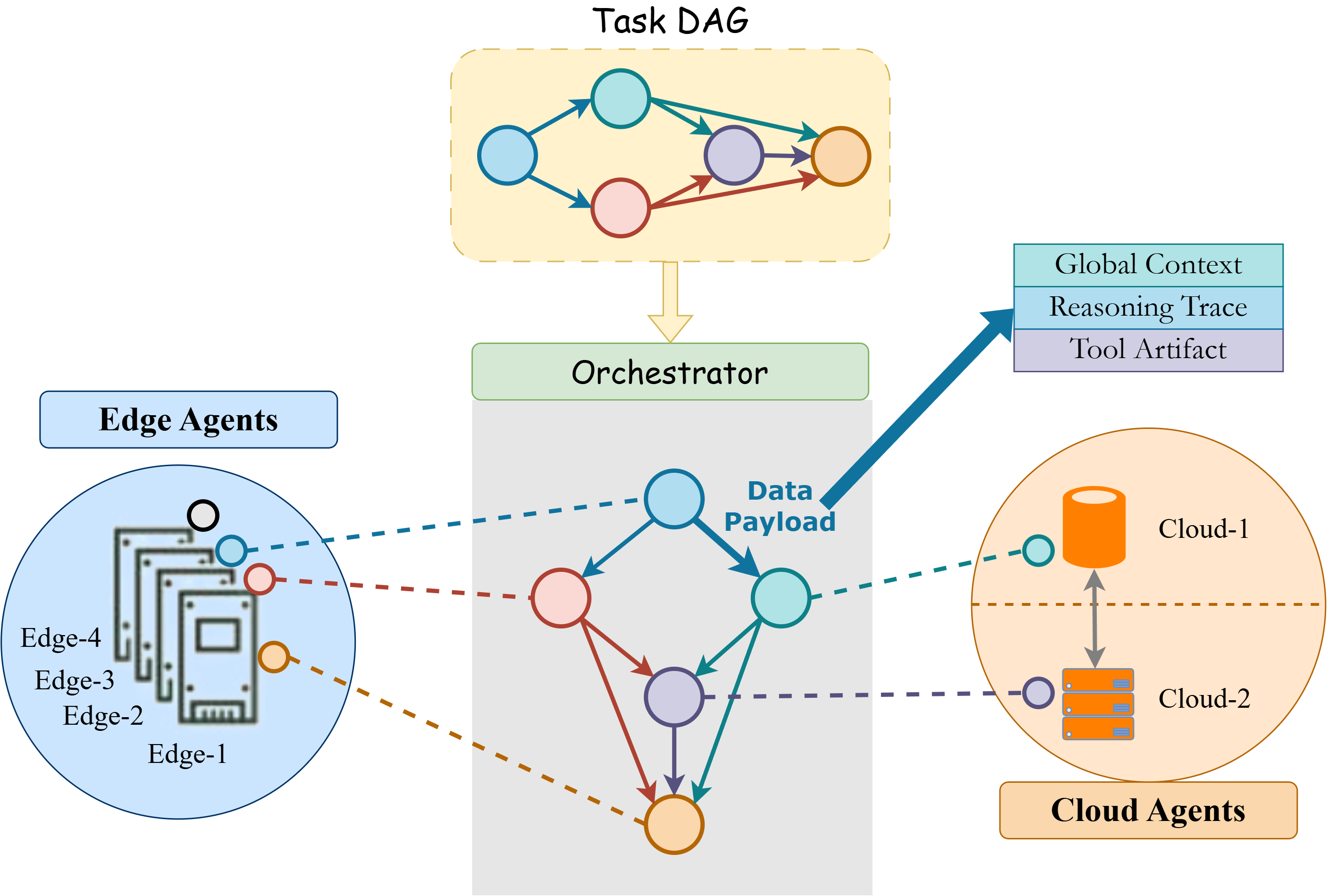}
	\caption{Agentic edge--cloud system model.}
	\label{fig:system_model}
\end{figure}

\subsection{Network Model}
\label{subsec:workflow_agents}

We consider an agentic edge--cloud system that hosts $M$ edge agents and $N$ cloud agents, as shown in Fig.~\ref{fig:system_model}. The set of execution agents is expressed as $A=A_{\mathrm{edge}}\cup A_{\mathrm{cloud}}$, where $|A_{\mathrm{edge}}| = M$ and $|A_{\mathrm{cloud}}| = N$. As described in Section II, these agents operate as microservice instances exposing specific capabilities. We assume that agents within the same tier (edge or cloud) are physically proximate, and the planner and orchestrator services are resident on a designated agent within the edge tier. Consequently, a user intent is initiated at the edge and then decomposed into a series of service requests, and fulfilled by the collaborative execution of edge and cloud agents.
{\color{black}The overall agentic process is dynamic and is not assumed to follow a single static DAG fixed in advance. For each scheduling decision, we represent the current execution plan supplied by the planner as a DAG, $G=(V,E)$, where $V$ is the set of service requests and $E$ encodes precedence constraints. ARES optimizes agent assignments and retries for this given DAG. The planner can generate different DAGs according to the user intent and task requirements, and the corresponding plans can be analyzed and executed using the same scheduling formulation.} For each edge $(i,j)\in E$, let $D_{ij}$ denote the artifact size produced by $i$ and consumed by $j$. For source requests, a virtual edge-side source node $0$ with $D_{0i}=\omega_0$ is added to account for the delivery of the initial global context.

In this DAG, a downstream request may require the immediate predecessor output together with the global instruction, accumulated reasoning traces, and tool-generated artifacts along its ancestor chain. This stateful dependency can be viewed as a non-Markovian workflow dependency induced by agent memory and tool artifacts~\cite{Wei2025,Lin2024}.

To quantify this, we adopt \emph{token count} as the standard unit of measure~\cite{Wu2024}, as it linearly correlates with both transmission latency and the key--value (KV) cache memory~\cite{Kwon2023} usage in Transformer models~\cite{Dao2022}. Let $\omega_0$ denote the token count of the initial global context and $\delta_k$ denote the incremental output size (tokens) generated by service request $k$.
The data payload $D_{ij}$ is modeled as the summation of the initial context and the outputs of all antecedent service requests in the reasoning chain leading to $i$:
\begin{equation}
	D_{ij} = \omega_0 + \sum_{k \in \mathrm{ancestors}(i)} \delta_k + \delta_i.
	\label{eq:context_gravity}
\end{equation}
Let $\beta$ denote the average number of bits per token. Since $D_{ij}$ and $D_i^{\mathrm{in}}$ are measured in tokens, their corresponding payload sizes in bits are $\beta D_{ij}$ and $\beta D_i^{\mathrm{in}}$, respectively.
This expression captures the \emph{data gravity} effect: as the workflow progresses, the propagated context grows and increases the communication cost of cross-tier placement~\cite{Yu2022}.

For retry migration, the reusable input state of request $i$ is defined as
\begin{equation}
	D_i^{\mathrm{in}}
	\triangleq
	\sum_{h\in\mathrm{pred}(i)} D_{hi},
	\label{eq:din_def}
\end{equation}
which aggregates the predecessor input streams materialized before the primary attempt and serves as the cross-tier migration payload~\cite{Liu2024}.

{\color{black}The reusable input state contains instructions, predecessor outputs, and tool-generated artifacts materialized before primary execution. During retry migration, this state is transferred to the selected agent to re-execute the service request. The request-success criterion determines whether the request completes or proceeds to another attempt.} 

Each service request $i$ is admissible only on a subset of agents $A_i\subseteq A$ and may be scheduled for up to $K_i$ attempts. The assignment of the $k$-th attempt is represented by
\begin{equation}
	x_{i,a}^{(k)} =
	\begin{cases}
		1, & \text{$k$-th attempt of $i$ is assigned to agent $a$,} \\[2pt]
		0, & \text{otherwise,}
	\end{cases}
\end{equation}
for all $i\in V$, $a\in A_i$, and $k\in\{1,\dots,K_i\}$. Each attempt uses at most one agent:
\begin{equation}
	\sum_{a\in A_i} x_{i,a}^{(k)} \le 1,
	\qquad
	\forall i \in V,\; k \in \{1,\dots,K_i\}.
	\label{eq:one_agent_per_attempt}
\end{equation}
The first attempt is the primary attempt; later attempts are optional retries. The retry-prefix constraint
\begin{equation}
	\sum_{a\in A_i}x_{i,a}^{(k)}
	\le
	\sum_{a\in A_i}x_{i,a}^{(k-1)},
	\qquad
	\forall i\in V,\; k=2,\ldots,K_i
	\label{eq:retry_prefix}
\end{equation}
ensures that a later retry is scheduled only after its preceding attempt.

For convenience, define $x_{i,a}\triangleq x_{i,a}^{(1)}$.
For each edge $(i,j)\in E$, each agent $b\in A_i$, and each agent
$a\in A_j$, we introduce a binary indicator
\begin{equation}
	z_{ij}^{b\to a}
	\triangleq
	x_{i,b}^{(1)}\,x_{j,a}^{(1)},
	\qquad
	\forall (i,j)\in E,\; b\in A_i,\; a\in A_j,
	\label{eq:z_var_def}
\end{equation}
which activates when the primary attempts of requests $i$ and $j$ are placed on agents $b$ and $a$, respectively.

For retry migration, define tier indicators
\begin{equation}
	e_i^{(k)}
	=
	\sum_{a\in A_i\cap A_{\mathrm{edge}}}x_{i,a}^{(k)},
	\qquad
	c_i^{(k)}
	=
	\sum_{a\in A_i\cap A_{\mathrm{cloud}}}x_{i,a}^{(k)},
	\label{eq:tier_indicator}
\end{equation}
and, for $k=2,\ldots,K_i$, edge-to-cloud (EC) and cloud-to-edge (CE) retry indicators
\begin{equation}
	m_i^{\mathrm{EC},(k)}
	=
	e_i^{(1)}c_i^{(k)},
	\qquad
	m_i^{\mathrm{CE},(k)}
	=
	c_i^{(1)}e_i^{(k)}.
	\label{eq:mig_indicator_def}
\end{equation}
Here $m_i^{\mathrm{EC},(k)}$ and $m_i^{\mathrm{CE},(k)}$ indicate EC and CE retries relative to the primary attempt.

\subsection{Latency Model}
\label{subsec:latency_model}

In this part, we introduce the latency model. It is important to note that our modeling focuses exclusively on the execution plane, including the runtime of agentic microservices and data transmission. The latency incurred by the control plane, specifically the intent decomposition by the planner and the scheduling decisions by the orchestrator, is regarded as a constant system setup overhead.

\subsubsection{Link-level transmission latency}

For a directed link from agent $b$ to agent $a$, the latency of transmitting payload $D_{ij}$ is
\begin{equation}
	T_{b\to a}(D_{ij})
	=
	L_{b\to a}
	+
	\frac{\beta D_{ij}}{R_{b\to a}},
	\label{eq:link_latency}
\end{equation}
which is interpreted as the communication cost for delivering the predecessor artifact to the primary execution site of service request $j$. Here, $L_{b\to a}$ is a fixed latency for the communication establishment between two agents and $R_{b\to a}$ is the achievable data rate from agent $b$ to $a$:

\begin{equation}
	R_{b\to a}
	=
	B_{b\to a}\log_2\!\bigl(1+\gamma_{b\to a}\bigr),
	\qquad
	\gamma_{b\to a}
	=
	\frac{P^{\mathrm{tx}}_{b\to a} h_{b\to a}}{N_0 B_{b\to a}},
\end{equation}
where $B_{b\to a}$, $h_{b\to a}$, $N_0$, and $\gamma_{b\to a}$ denote bandwidth, channel power gain, noise spectral density, and received signal-to-noise ratio (SNR), respectively.

Due to high-speed local connectivity, \emph{intra-tier} latency is negligible compared to cross-tier transmission. Thus, if predecessor agent $b$ and successor agent $a$ are in the same tier, their transmission latency is approximated as zero.
\begin{equation}
	T_{b\to a}(D_{ij}) \approx 0,
	\quad
	\text{if } \{a,b\} \subseteq A_{\mathrm{edge}} \text{ or } \{a,b\} \subseteq A_{\mathrm{cloud}}.
	\label{eq:local_latency}
\end{equation}

\subsubsection{Single-attempt local latency}

Let $\mathrm{pred}(j)$ denote the predecessor set of request $j$:
\[
	\mathrm{pred}(j)\triangleq\{i\in V : (i,j)\in E\}.
\]

The local latency of one attempt of request $i$ on agent $a\in A_i$ is
\begin{equation}
	\ell_{i,a}
	=
	\phi_{i,a}
	+
	\frac{C_i}{f_a}
	+
	A^{\mathrm{act}}_{i,a}.
	\label{eq:local_time}
\end{equation}
Here $\phi_{i,a}$ denotes local context loading and materialization overhead on agent $a$, $C_i/f_a$ is the model inference latency under workload $C_i$ and processing throughput $f_a$, and $A^{\mathrm{act}}_{i,a}$ aggregates the tool or action-call delay.

Furthermore, before the primary attempt of request $i$ starts, 
the predecessor context required by request $i$ should be available 
at the agent selected for its primary execution. We define the 
corresponding latency as
\begin{equation}
	T_i^{\mathrm{in}}
	=
	\sum_{h\in \mathrm{pred}(i)}
	\sum_{b\in A_h}
	\sum_{a\in A_i}
	z_{hi}^{b\to a}T_{b\to a}(D_{hi}),
	\label{eq:input_transfer_time}
\end{equation}
where $z_{hi}^{b\to a}=x_{h,b}^{(1)}x_{i,a}^{(1)}$ follows~\eqref{eq:z_var_def}. 
This term accounts for delivering the accumulated context from the 
primary execution sites of the predecessors to the primary execution 
site of request $i$. 

\subsubsection{Multi-attempt latency}

The local latency of the $k$-th attempt of request $i$ is
\begin{equation}
	t_i^{\mathrm{loc},(k)}
	=
	\sum_{a\in A_i}
	x_{i,a}^{(k)}\,\ell_{i,a},
	\label{eq:time_k}
\end{equation}
where $\ell_{i,a}$ is defined in~\eqref{eq:local_time}. A cross-tier retry migrates the input state $D_i^{\mathrm{in}}$ with latency
\begin{equation}
	T_i^{\mathrm{mig},(k)}
	=
	m_i^{\mathrm{EC},(k)}
	\frac{\beta D_i^{\mathrm{in}}}{R_{\mathrm{EC}}}
	+
	m_i^{\mathrm{CE},(k)}
	\frac{\beta D_i^{\mathrm{in}}}{R_{\mathrm{CE}}},
	\label{eq:mig_time}
\end{equation}
where $R_{\mathrm{EC}}$ and $R_{\mathrm{CE}}$ are the effective edge-to-cloud and cloud-to-edge state-transfer rates. Same-tier retries have $m_i^{\mathrm{EC},(k)}=m_i^{\mathrm{CE},(k)}=0$ and therefore incur no cross-tier migration latency.
For robust analysis, the worst-case duration of request $i$ is
\begin{equation}
	T_i^{\mathrm{wc}}
	=
	T_i^{\mathrm{in}}
	+
	\sum_{k=1}^{K_i} t_i^{\mathrm{loc},(k)}
	+
	\sum_{k=2}^{K_i} T_i^{\mathrm{mig},(k)}.
	\label{eq:time_wc}
\end{equation}
This expression counts the primary input transfer once, adds the local latency of all scheduled attempts, and includes cross-tier retry migration.

\subsubsection{Workflow latency}
Let $S_i$ and $F_i$ denote the start and finish times of request $i$. The finish time covers the worst-case duration:
\begin{equation}
	F_i
	\ge
	S_i
	+
	T_i^{\mathrm{in}}
	+
	\sum_{k=1}^{K_i} t_i^{\mathrm{loc},(k)}
	+
	\sum_{k=2}^{K_i} T_i^{\mathrm{mig},(k)}
	\qquad
	\forall i\in V.
	\label{eq:finish_robust}
\end{equation}
Precedence constraints require each request to start after its predecessors finish:
\begin{equation}
	S_j \ge F_i,
	\quad
	\forall (i,j)\in E,
	\qquad
	S_i \ge 0,\;
	F_i \ge 0,
	\quad
	\forall i\in V.
	\label{eq:precedence}
\end{equation}

The total latency of the workflow is defined as
\[
	T_{\mathrm{DAG}}
	\triangleq
	\max_{i\in V} F_i.
\]

The service latency budget is
\begin{equation}
	T_{\mathrm{DAG}} \le T_{\max}.
	\label{eq:deadline}
\end{equation}

\subsection{Energy Model}
\label{subsec:energy_model}

In this part, we introduce the energy model. Edge agents are typically battery-powered devices with strict energy budgets, whereas cloud agents are grid-powered servers where energy consumption is not a hard constraint for service continuity. Therefore, our energy model exclusively quantifies the battery consumption of the edge agents, including their computation and transmission costs, while excluding the energy consumption of cloud servers.

\subsubsection{Transmission energy}

For a directed link from agent $b$ to agent $a$, let $P^{\mathrm{tx}}_{b\to a}$ be the transmission power of $b$. The transmission energy for payload $D_{ij}$ is
\begin{equation}
	E^{\mathrm{tx}}_{b\to a}(D_{ij})
	=
	P^{\mathrm{tx}}_{b\to a}\,\frac{\beta D_{ij}}{R_{b\to a}}.
	\label{eq:link_energy}
\end{equation}

As in~\eqref{eq:local_latency}, intra-tier transmission energy is approximated as zero:
\begin{equation}
	E^{\mathrm{tx}}_{b\to a}(D_{ij}) \approx 0,
	\quad
	\text{if } \{a,b\} \subseteq A_{\mathrm{edge}} \text{ or } \{a,b\} \subseteq A_{\mathrm{cloud}}.
\end{equation}

Since cloud transmission power does not deplete edge batteries, we only account for cases where the agent $b$ is an edge node (i.e., $b \in A_{\mathrm{edge}}$). Using $z_{ij}^{b\to a}$, the total edge transmission energy is
\begin{equation}
	E^{\mathrm{edge\_tx}}
	=
	\sum_{(i,j)\in E}
	\sum_{b\in A_i \cap A_{\mathrm{edge}}}
	\sum_{a\in A_j}
	z_{ij}^{b\to a}\,E^{\mathrm{tx}}_{b\to a}(D_{ij}).
	\label{eq:edge_energy_sum}
\end{equation}
When a retry is rebound from an edge primary execution to a cloud retry execution, the already materialized input state $D_i^{\mathrm{in}}$ should be uploaded once more. We model the corresponding migration energy as
\begin{equation}
	E_i^{\mathrm{mig},(k)}
	=
	m_i^{\mathrm{EC},(k)}
	e^{\mathrm{mig}} D_i^{\mathrm{in}},
	\label{eq:mig_energy}
\end{equation}
for every retry index $k\ge 2$, where $e^{\mathrm{mig}}$ is the edge energy cost per migrated token. Aggregating over all retries yields the total edge migration energy:
\begin{equation}
	E^{\mathrm{edge\_mig}} = \sum_{i\in V}\sum_{k=2}^{K_i} E_i^{\mathrm{mig},(k)}.
\end{equation}

\subsubsection{Computation energy}

Each agent $a$ has an average computation power $P_a^{\mathrm{comp}}$, which specifies the average power draw of the agent while it executes the reasoning phase of service requests. The computation energy of one attempt of request $j$ on agent $a$ is
\begin{equation}
	e^{\mathrm{comp}}_{j,a}
	=
	P_a^{\mathrm{comp}}\,\frac{C_j}{f_a}.
	\label{eq:comp_energy}
\end{equation}

For request $i$, the edge computation energy over all scheduled attempts is
\begin{equation}
	E_i^{\mathrm{wc, edge}}
	=
	\sum_{k=1}^{K_i}
	\sum_{a\in A_i \cap A_{\mathrm{edge}}}
	x_{i,a}^{(k)}\,e^{\mathrm{comp}}_{i,a}.
	\label{eq:energy_wc}
\end{equation}

The total edge energy is the sum of computation, primary transmission, and retry migration:
\begin{align}
	E_{\mathrm{tot}} & = \sum_{i\in V} E_i^{\mathrm{wc, edge}}
	+ E^{\mathrm{edge\_tx}} + E^{\mathrm{edge\_mig}} \nonumber                                                                                                 \\
	                 & = \sum_{i\in V} \left( \sum_{k=1}^{K_i} \sum_{a\in A_i \cap A_{\mathrm{edge}}} x_{i,a}^{(k)}\,e^{\mathrm{comp}}_{i,a} \right) \nonumber \\
	                 & + \sum_{(i,j)\in E}\sum_{b\in A_i \cap A_{\mathrm{edge}}}\sum_{a\in A_j} z_{ij}^{b\to a}\,E^{\mathrm{tx}}_{b\to a}(D_{ij}) \nonumber    \\
	                 & + \sum_{i\in V}\sum_{k=2}^{K_i} E_i^{\mathrm{mig},(k)}. \label{eq:energy_total}
\end{align}
The edge battery budget is
\begin{equation}
	E_{\mathrm{tot}} \le E_{\max}.
	\label{eq:energy_budget}
\end{equation}

\section{Problem Formulation}
\label{sec:problem_formulation}

Based on the system model established in Section~\ref{sec:system_model}, we now formulate the reliability-oriented agentic workflow orchestration problem. The primary objective is to maximize the reliability of the entire workflow while satisfying the latency and energy constraints derived above.

To quantify reliability, we consider the success probability of each service request. Each service request $i$ produces an output whose quality is represented by $Q_i$, which should exceed a threshold $\theta_i$. When service request $i$ runs on agent $a\in A_i$, the base pass probability of a single attempt is defined as
\begin{equation}
	p_{i,a}
	\triangleq
	\Pr\!\bigl(Q_i \ge \theta_i \,\big|\, \text{service request $i$ runs on agent $a$}\bigr).
	\label{eq:pass_prob}
\end{equation}

{\color{black}
The base pass probability is estimated from benchmark measurements for the corresponding service request type and agent. The profiles describe task--model performance under the recorded prompting and generation settings and can be updated as measurements or execution conditions change.
}

{\color{black}
For attempt $k$, $q_{i,a}^{(k)}$ approximates the pass probability after the preceding $k-1$ attempts have failed, with $q_{i,a}^{(1)}=p_{i,a}$. The profiles average over detailed failure histories. The aggregated attempt probability is
}
\begin{equation}
	p_i^{(k)}
	=
	\sum_{a\in A_i} x_{i,a}^{(k)}\,\textcolor{black}{q_{i,a}^{(k)}}.
	\label{eq:pass_prob_k}
\end{equation}
{\color{black}
The product of conditional failure factors below follows the chain rule, using the profiles as approximations to those factors. Service request execution stops as soon as one attempt succeeds.
}

The probability that service request $i$ fails after all $K_i$ allowed attempts is
\begin{equation}
	P_i^{\mathrm{fail}}
	=
	\prod_{k=1}^{K_i}
	\bigl(1 - p_i^{(k)}\bigr)
	=
	\prod_{k=1}^{K_i}
	\left(
	1
	-
	\sum_{a\in A_i} x_{i,a}^{(k)}\,\textcolor{black}{q_{i,a}^{(k)}}
	\right),
\end{equation}
and the effective success probability of service request $i$ is
\begin{equation}
	P_i^{\mathrm{succ}}
	=
	1 - P_i^{\mathrm{fail}}
	=
	1
	-
	\prod_{k=1}^{K_i}
	\left(
	1
	-
	\sum_{a\in A_i} x_{i,a}^{(k)}\,\textcolor{black}{q_{i,a}^{(k)}}
	\right).
	\label{eq:node_eff_prob}
\end{equation}

Different patterns of multi-attempt assignments are captured by the sequence $\{x_{i,a}^{(k)}\}_{k=1}^{K_i}$ and lead to different values of $P_i^{\mathrm{succ}}$. Repeated assignments within the same tier correspond to local or same-tier retries, whereas assignments that move across edge and cloud tiers activate the migration indicators in~\eqref{eq:mig_indicator_def}.

The orchestrator jointly decides the multi-attempt execution sequence
$\mathbf{x}=\{x_{i,a}^{(k)}\}$ and a feasible schedule
$\mathbf{S}=\{S_i\}$
for all service requests in the DAG. The objective is to maximize the reliability of the entire workflow while satisfying timing and energy constraints:
\begin{equation}
	\label{eq:objective_prob}
	\begin{multlined}
		P_{\mathrm{DAG}}
		=
		\prod_{i\in V} P_i^{\mathrm{succ}}
		=
		\prod_{i\in V}
		\left[
			1
			-
			\prod_{k=1}^{K_i}
			\left(
			1
			-
			\sum_{a\in A_i}
			x_{i,a}^{(k)}\,\textcolor{black}{q_{i,a}^{(k)}}
			\right)
			\right],
	\end{multlined}
\end{equation}
where $P_i^{\mathrm{succ}}$ is defined in~\eqref{eq:node_eff_prob}.

Our objective is to maximize the end-to-end workflow reliability $P_{\mathrm{DAG}}$ by jointly optimizing the multi-attempt agent assignment strategy $\mathbf{x}$, the primary transfer and retry-migration indicators $(\mathbf{z},\mathbf{m})$, and the specific execution schedule $(\mathbf{S},\mathbf{F})$. Thus, the optimization problem can be formulated as follows:
\begin{align}
	\max_{\mathbf{x},\mathbf{z},\mathbf{m},\mathbf{S},\mathbf{F}}\quad
	 &
	P_{\mathrm{DAG}}
	\label{prob:original}
	\\[2pt]
	\text{s.t.}\quad
	 &
	\eqref{eq:one_agent_per_attempt},\;
	\eqref{eq:retry_prefix},\;
	\eqref{eq:finish_robust},\;
	\eqref{eq:precedence},\;
	\eqref{eq:deadline},\;
	\eqref{eq:energy_budget},
	\nonumber \\[2pt]
	 &
	x_{i,a}^{(k)} \in \{0,1\},
	\nonumber \\[-2pt]
	&\quad
	\forall i\in V,\;
	a\in A_i,\;
	k\in\{1,\dots,K_i\},
	\nonumber \\[2pt]
	 &
	z_{ij}^{b\to a} \in \{0,1\},
	\quad
	\forall (i,j)\in E,\;
	b\in A_i,\;
	a\in A_j,
	\nonumber \\[2pt]
	&
	m_i^{\mathrm{EC},(k)},\;
	m_i^{\mathrm{CE},(k)}
	\in \{0,1\},
	\nonumber \\[-2pt]
	&\quad
	\forall i\in V,\;
	k=2,\ldots,K_i,
	\nonumber \\[2pt]
	&
	S_i \ge 0,\;
	F_i \ge 0,
	\quad
	\forall i\in V.
\end{align}

Constraint~\eqref{eq:one_agent_per_attempt} enforces that each attempt of each service request is assigned to at most one admissible agent, and constraint~\eqref{eq:retry_prefix} ensures that retries are scheduled in prefix order. Constraint~\eqref{eq:finish_robust}, together with the precedence relations in~\eqref{eq:precedence}, ensures that every service request starts only after all its predecessors have completed and that the schedule reserves enough time for the once-only primary input transfer, all scheduled local attempts, and any cross-tier retry migration. Constraint~\eqref{eq:deadline} limits the total latency $T_{\mathrm{DAG}}$ of the workflow by the time bound $T_{\max}$. Constraint~\eqref{eq:energy_budget} restricts the total edge energy $E_{\mathrm{tot}}$ defined in~\eqref{eq:energy_total} to be no larger than $E_{\max}$; this energy includes every edge-side execution attempt, primary edge-originated context transmission once, and edge-to-cloud retry migration, but excludes cloud-to-edge sending energy. Constraints on $x_{i,a}^{(k)}$, $z_{ij}^{b\to a}$, $m_i^{\mathrm{EC},(k)}$, and $m_i^{\mathrm{CE},(k)}$ guarantee that scheduling and migration decisions are discrete, and the non-negativity constraints on $S_i$ and $F_i$ rule out negative start or finish times.

\section{Solution to the Reliability-Oriented Agentic Workflow Orchestration Problem}
\label{sec:solution}

The optimization problem in~\eqref{prob:original} is a mixed-integer nonlinear optimization problem. Its main difficulty lies in the reliability objective, which contains nested probability products coupled with discrete assignment decisions. We therefore optimize a reliability surrogate that preserves the reliability-oriented scheduling objective while yielding a tractable deterministic formulation.

To address these challenges, we develop a three-stage solution framework that converts a surrogate of the original formulation into a tractable standard form with rigorous optimality guarantees for the resulting surrogate problem:

\begin{enumerate}
	\item \textbf{Concave Reformulation:} We first derive a tractable surrogate objective function. By \textcolor{black}{deriving a} lower bound for the reliability metric, we transform the reliability-oriented objective into a mathematically consistent convex surrogate problem.
	\item \textbf{Linear Transformation:} To handle the transcendental functions in the convex model, we employ a high-precision piecewise approximation technique~\cite{Ambrosio2010}. This step converts the nonlinear surrogate objective into a set of linear constraints, reshaping the surrogate problem into a canonical MILP.
	\item \textbf{Deterministic Optimization:} Finally, we develop a systematic branch-and-bound algorithm to solve the linearized surrogate MILP. This algorithm navigates the discrete decision space and identifies globally optimal solutions for the surrogate formulation.
\end{enumerate}

\subsection{Concave Reformulation}
\label{subsec:transform}

{\color{black}
The principal analytical difficulty arises from the structure of the reliability objective. Let $s_i^{(k)} \triangleq \sum_{a \in A_i} x_{i,a}^{(k)} q_{i,a}^{(k)}$ denote the conditional pass-probability factor of the $k$-th attempt of request $i$. Under the adopted reliability model, the end-to-end workflow reliability is given by
}
\begin{equation}
	P_{\mathrm{DAG}} = \prod_{i \in V} P_i^{\mathrm{succ}} = \prod_{i \in V} \left[ 1 - \prod_{k=1}^{K_i} \left( 1 - s_i^{(k)} \right) \right].
	\label{eq:obj_exact}
\end{equation}
The nested product form in~\eqref{eq:obj_exact} induces high-order polynomial interactions among the binary variables. The resulting objective is highly non-convex, which motivates a surrogate objective that is both analytically controlled and algorithmically tractable.

We begin by establishing a lower bound on the node-level success probability through a standard exponential inequality.

\begin{lemma}
	\label{lem:exp_bound}
	For any failure probability term $(1-s)$ where $s \in [0,1]$, it holds that $1 - s \le e^{-s}$. \textcolor{black}{Consequently, applying the inequality to the conditional failure factors gives:}
	\begin{equation}
		\prod_{k=1}^{K_i} (1 - s_i^{(k)}) \le \exp\left( - \sum_{k=1}^{K_i} s_i^{(k)} \right).
	\end{equation}
\end{lemma}
\noindent\emph{Proof:} See Appendix~A in the supplemental material.

Let $u_i \triangleq \sum_{k=1}^{K_i} s_i^{(k)}$ denote the \textit{cumulative success mass} of request $i$. This quantity serves as a linear proxy for the aggregate reliability contribution allocated to that request. By applying Lemma~\ref{lem:exp_bound}, we obtain the lower bound
\begin{equation}
	P_i^{\mathrm{succ}} \ge 1 - e^{-u_i} \triangleq \widetilde{P}_i(u_i).
\end{equation}

To characterize the quality of this surrogate, we next place the true node-level success probability between the exponential lower bound and \textcolor{black}{the upper bound $\min\{u_i,1\}$}.

\begin{proposition}
	\label{prop:sandwich}
	For each service request $i$, the true success probability satisfies
	\begin{equation}
		1 - e^{-u_i} \le P_i^{\mathrm{succ}} \le \min \{ u_i, 1 \}.
		\label{eq:sandwich}
	\end{equation}
\end{proposition}
\noindent\emph{Proof:} See Appendix~B in the supplemental material.

We now quantify the approximation error explicitly. Let $\Delta_i \triangleq P_i^{\mathrm{succ}} - \widetilde{P}_i(u_i)$ denote the gap between the exact and surrogate node-level reliabilities. Then the following bound holds.

\begin{theorem}
	\label{thm:error_gap}
	For any service request $i$ with $s_i^{(k)} \in [0,1)$ for all $k$, the approximation gap satisfies
	\begin{equation}
		\Delta_i \le e^{-u_i} \sum_{k=1}^{K_i} \frac{(s_i^{(k)})^2}{2(1 - s_i^{(k)})}.
		\label{eq:error_bound}
	\end{equation}
\end{theorem}
\noindent\emph{Proof:} See Appendix~C in the supplemental material.

Motivated by this lower bound, we define the workflow-level surrogate objective as the sum of logarithmic node utilities:
\begin{equation}
	\mathcal{F}(\mathbf{u}) \triangleq \sum_{i \in V} \log(\widetilde{P}_i(u_i)) = \sum_{i \in V} \log(1 - e^{-u_i}).
	\label{eq:surrogate_obj}
\end{equation}
The remaining key question is whether this reformulation yields a concave maximization objective over the continuous relaxation.

\begin{theorem}
	\label{thm:concavity}
	Let $g:(0,\infty) \to \mathbb{R}$ be defined by
	\begin{equation}
		g(u) \triangleq \log(1 - e^{-u}).
	\end{equation}
	Then $g$ is strictly concave on $(0,\infty)$.
\end{theorem}
\noindent\emph{Proof:} See Appendix~D in the supplemental material.

Consequently, maximizing $\mathcal{F}(\mathbf{u})$ over a linear feasible region yields a convex optimization model in the standard sense of concave maximization. This reformulation provides the analytical foundation for the deterministic optimization procedure developed next.

\subsection{Linearization Transformation}
\label{subsec:linearization}

Although Section~\ref{subsec:transform} yields a convex reformulation, the surrogate objective contains transcendental logarithmic terms. To recover computational tractability while preserving the lower-bound property, we adopt a high-accuracy piecewise-linear approximation.

We first specify the variables used in the linearized model. Let $\mathbf{x}=\{x_{i,a}^{(k)}\}$, $\mathbf{z}=\{z_{ij}^{b \to a}\}$, and $\mathbf{m}=\{m_i^{\mathrm{EC},(k)},m_i^{\mathrm{CE},(k)}\}$ denote the binary assignment, link-activation, and retry-migration variables, respectively. Let $\mathbf{S}=\{S_i\}$ and $\mathbf{F}=\{F_i\}$ denote the scheduling times. To linearize the reliability term, we introduce auxiliary variables $\mathbf{u}=\{u_i\}$ for the cumulative success mass, $\mathbf{w}=\{w_i\}$ for the surrogate utility values, and interpolation weights $\boldsymbol{\lambda}_i = [\lambda_{i,0}, \dots, \lambda_{i,H}]^T$.

The coupling between the discrete assignment variables and the continuous reliability model is captured by
\begin{equation}
	\label{eq:def_u_link}
	u_i = \sum_{k=1}^{K_i} \sum_{a \in A_i} x_{i,a}^{(k)} \textcolor{black}{q_{i,a}^{(k)}}, \quad \forall i \in V.
\end{equation}
To linearize the nonlinear mapping $g(u_i)=\log(1-e^{-u_i})$, we discretize its domain into $H$ intervals with breakpoints $\{\hat{u}_m\}$ and precompute the values $\hat{g}_m \triangleq g(\hat{u}_m)$. The pair $(u_i,w_i)$ is then represented through convex interpolation over these breakpoints:
\begin{equation}
	\label{eq:def_pla}
	\begin{aligned}
		u_i                          & = \sum_{m=0}^{H} \hat{u}_m \lambda_{i,m}, \\
		w_i                          & = \sum_{m=0}^{H} \hat{g}_m \lambda_{i,m}, \\
		\sum_{m=0}^{H} \lambda_{i,m} & = 1, \qquad \forall i \in V.
	\end{aligned}
\end{equation}

In addition to the objective, the model contains bilinear logical products in the primary transfer indicators $z_{ij}^{b \to a} = x_{i,b}^{(1)} x_{j,a}^{(1)}$ and the retry-migration indicators in~\eqref{eq:mig_indicator_def}. For any binary product $q=uv$ with $u,v\in\{0,1\}$, define the standard McCormick envelope~\cite{McCormick1976} as
\begin{equation}
	\mathcal{M}(q;u,v)
	\triangleq
	\{q\le u,\; q\le v,\; q\ge u+v-1,\; q\ge 0\}.
	\label{eq:mccormick_envelope}
\end{equation}
Since both factors are binary, \eqref{eq:mccormick_envelope} is an exact linear representation of $q=uv$. Let $\mathcal{C}_{\mathrm{Mc}}$ collect these envelopes for all binary products:
\begin{equation}
	\begin{aligned}
		\mathcal{C}_{\mathrm{Mc}}\triangleq\{&
		\mathcal{M}(z_{ij}^{b\to a};x_{i,b}^{(1)},x_{j,a}^{(1)}),\quad
		\substack{\forall (i,j)\in E,\\ b\in A_i,\ a\in A_j};\\
		&
		\mathcal{M}(m_i^{\mathrm{EC},(k)};e_i^{(1)},c_i^{(k)}),\quad
		\substack{\forall i\in V,\\ k=2,\ldots,K_i};\\
		&
		\mathcal{M}(m_i^{\mathrm{CE},(k)};c_i^{(1)},e_i^{(k)}),\quad
		\substack{\forall i\in V,\\ k=2,\ldots,K_i}
		\}.
	\end{aligned}
	\label{eq:mc_set}
\end{equation}
The resulting latency constraints are built from the primary input transfer $T_i^{\mathrm{in}}$, the local execution latency of all scheduled attempts, and the cross-tier migration latency.

Combining these definitions with the system constraints in Section~\ref{sec:system_model}, we obtain the following unified MILP formulation:

\begin{subequations}
	\label{prob:milp}
	\begin{align}
		\max_{\mathbf{x},\mathbf{z},\mathbf{m},\mathbf{S},\mathbf{F},\mathbf{u},\mathbf{w},\boldsymbol{\lambda}} \quad & \sum_{i \in V} w_i \label{eq:obj}                                                                                                                                                                         \\
		\textrm{s.t.} \quad     & \begin{aligned}[t]
			                        & \eqref{eq:retry_prefix},\ \eqref{eq:finish_robust},\ \eqref{eq:precedence},\ \eqref{eq:deadline},\ \eqref{eq:energy_budget},       \\
			                        & \eqref{eq:def_u_link},\ \eqref{eq:def_pla},
		                        \end{aligned} \label{eq:c_defs_ref}                                                                                                          \\
		                        & \mathcal{C}_{\mathrm{Mc}}, \label{eq:c_mc}                                                                                                                                \\
		                        & \begin{aligned}[t]
			                        & \forall i \in V,\ \exists\, r_i \in \{0,\dots,H-1\},                                      \\
			                        & \text{s.t. } \lambda_{i,m}=0,\ \forall m \notin \{r_i,r_i+1\}
		                        \end{aligned} \label{eq:c_sos}                                                                                                               \\
		                        & \sum_{a \in A_i} x_{i,a}^{(1)} = 1, \quad \forall i \in V \label{eq:c_primary_must}                                                                                               \\
		                        & \sum_{a \in A_i} x_{i,a}^{(k)} \le 1, \quad \forall i \in V, k \ge 2 \label{eq:c_backup_opt}                                                                                      \\
		                        & \mathbf{x}, \mathbf{z}, \mathbf{m} \in \{0, 1\}, \label{eq:c_binary_vars}                                                                                                          \\
		                        & \mathbf{S}, \mathbf{F}, \mathbf{u}, \boldsymbol{\lambda} \ge 0,\quad w_i \le 0. \label{eq:c_vars}
	\end{align}
\end{subequations}

Constraint~\eqref{eq:c_defs_ref} collects the constitutive relations for latency, energy, retry-prefix ordering, reliability mapping, and piecewise interpolation. The compact constraint set $\mathcal{C}_{\mathrm{Mc}}$ contains the exact McCormick linearizations for the primary transfer indicators and the retry-migration indicators. Since all factors in these products are binary, these envelopes exactly represent the original bilinear logical relations. Constraint~\eqref{eq:c_sos} ensures that, for each request, only two adjacent interpolation weights may be nonzero.

\subsection{Global Optimization Algorithm}
\label{subsec:algorithm}

The formulation in Section~\ref{subsec:linearization} is an MILP. Although both the objective and constraints are linear, the feasible set remains discrete because of the binary assignment variables and the adjacent-breakpoint restriction in the interpolation variables. To solve the linearized surrogate MILP to global optimality, we employ a deterministic branch-and-bound procedure based on implicit enumeration.

The algorithm proceeds through the standard steps of relaxation, bounding, and pruning. For each search node, we first solve a linear programming (LP) relaxation obtained by relaxing the binary variables and the interpolation restrictions. The resulting relaxation value provides a valid upper bound on all feasible integer solutions contained in that node. A node whose upper bound is no larger than the incumbent objective value can be pruned safely.

Whenever the relaxation solution violates the original discrete model, the algorithm branches on the offending structure. Fractional binary variables are handled through standard binary branching. Violations of the interpolation logic are handled through breakpoint-interval branching, which partitions the admissible breakpoint interval and thereby refines the approximation region explored by the subsequent child nodes.

Algorithm~\ref{alg:bnb} summarizes the complete optimization procedure. At each node, the LP relaxation is constructed with latency constraints based on the once-only primary input transfer, the local execution latency of all scheduled attempts, and the cross-tier retry-migration latency. The algorithm maintains a global lower bound through the incumbent feasible solution. For an optional gap-based stopping rule, define
\begin{equation}
	U^\star \triangleq \max_{\mathcal{P} \in \mathcal{L}} \bar{v}(\mathcal{P}),
	\label{eq:global_upper_bound}
\end{equation}
where $\bar{v}(\mathcal{P})$ denotes any valid upper bound associated with the active node $\mathcal{P}$, for example its relaxation value or an inherited parent bound prior to processing. The procedure may terminate either when the active-node list becomes empty or when the gap $U^\star-L^\star$ falls below a prescribed tolerance.
\begin{algorithm}[ht]
	\caption{Tree-Search Algorithm for Global Surrogate Optimization}
	\label{alg:bnb}
	\begin{algorithmic}[1]
		\REQUIRE System parameters (DAG $G$, \textcolor{black}{conditional pass probabilities $q_{i,a}^{(k)}$}, budgets $T_{\max}, E_{\max}$); Linearization grid (breakpoints $\hat{u}_m$, values $\hat{g}_m$); Optimality tolerance $\epsilon$.
		\ENSURE Globally optimal plan for the linearized surrogate MILP (assignment $\mathbf{x}^\star$, routing $\mathbf{z}^\star$, migration $\mathbf{m}^\star$, schedule $\mathbf{S}^\star, \mathbf{F}^\star$) and optimal surrogate value $J^\star$.

		\STATE \textit{Initialize}:
		\STATE $\mathcal{L} \leftarrow \{ \text{Root Problem} \}$.
		\STATE $L^\star \leftarrow -\infty$ (Global Surrogate Lower Bound).
		\STATE $(\mathbf{x}^\star, \mathbf{z}^\star, \mathbf{m}^\star, \mathbf{S}^\star, \mathbf{F}^\star) \leftarrow \emptyset$.

		\WHILE{$\mathcal{L} \neq \emptyset$}
		\STATE \textbf{Step 1: Selection}
		\STATE Select and remove a subproblem $\mathcal{P}_k$ from $\mathcal{L}$.

		\STATE \textbf{Step 2: Relaxation}
		\STATE Solve the LP relaxation of $\mathcal{P}_k$ to obtain the solution vector $\mathbf{y}_k$ and the upper bound value $v_k$.

		\STATE \textbf{Step 3: Pruning by Bound}
		\IF{Relaxation is infeasible \textbf{OR} $v_k \le L^\star$}
		\STATE Discard $\mathcal{P}_k$ (Prune).
		\STATE \textbf{continue}
		\ENDIF

		\STATE \textbf{Step 4: Feasibility Check \& Incumbent Update}
		\IF{$\mathbf{y}_k$ satisfies all binary integrality and adjacency constraints}
		\IF{$v_k > L^\star$}
		\STATE $L^\star \leftarrow v_k$.
		\STATE Extract $(\mathbf{x}^\star, \mathbf{z}^\star, \mathbf{m}^\star, \mathbf{S}^\star, \mathbf{F}^\star)$ from $\mathbf{y}_k$ (Update Incumbent).
		\ENDIF
		\STATE Discard $\mathcal{P}_k$ (Prune by Optimality).
		\STATE \textbf{continue}
		\ENDIF

		\STATE \textbf{Step 5: Branching}
		\STATE Identify a violation in $\mathbf{y}_k$ (either a fractional binary variable or a violated interpolation set).
		\STATE Partition $\mathcal{P}_k$ into two child subproblems $\mathcal{P}_{k,1}, \mathcal{P}_{k,2}$ by imposing discrete restrictions (binary fixing or index-domain splitting).
		\STATE Add $\mathcal{P}_{k,1}, \mathcal{P}_{k,2}$ to $\mathcal{L}$.
		\ENDWHILE

		\RETURN $\mathbf{x}^\star, \mathbf{z}^\star, \mathbf{m}^\star, \mathbf{S}^\star, \mathbf{F}^\star, J^\star = L^\star$.
	\end{algorithmic}
\end{algorithm}

\subsection{Performance Analysis}
In this part, we analyze the computational complexity of the proposed branch-and-bound algorithm and establish its finite termination and optimality properties.

\begin{theorem}[Complexity Analysis]
	\label{thm:complexity}
	Consider a request DAG with node set $V$ and edge set $E$. For each request $i$, let $K_i$ denote the maximum number of attempts and $A_i$ the admissible agent set. Let $H$ be the resolution of the piecewise-linear approximation. The worst-case time complexity of the proposed global optimization algorithm for the linearized surrogate MILP is given by:
	\begin{equation}
		\mathcal{T}_{\text{worst}} = \mathcal{O}\left( 2^{N_{\mathrm{bin}}} H^{|V|} \cdot \mathrm{poly}(N_{\mathrm{var}}, N_{\mathrm{con}}) \right),
	\end{equation}
	where $N_{\mathrm{bin}} = \sum_{i \in V} K_i |A_i| + \sum_{(i,j) \in E} |A_i||A_j| + 2\sum_{i\in V}(K_i-1)$ represents the total number of binary decision variables, including the retry-migration indicators, and $\text{poly}(N_{\mathrm{var}}, N_{\mathrm{con}})$ denotes the polynomial time complexity required to solve a single LP relaxation with $N_{\mathrm{var}}$ variables and $N_{\mathrm{con}}$ constraints. The added retry-prefix and migration-linearization constraints increase $N_{\mathrm{con}}$ by $O(\sum_i(K_i-1))$.
\end{theorem}
\noindent\emph{Proof:} See Appendix~E in the supplemental material.

{\color{black}The bound describes the worst case of exploring all discrete assignments and interpolation intervals. In practice, branch-and-bound uses feasibility checks and incumbent bounds to prune subproblems. Presolve, cutting planes, and primal heuristics can further reduce the search effort.}

\begin{theorem}[Finite Termination and Optimality]
	\label{thm:convergence}
	Let $J^\star$ denote the globally optimal value of the linearized surrogate MILP in problem~\eqref{prob:milp}. If Algorithm~\ref{alg:bnb} is executed until the active-node list $\mathcal{L}$ becomes empty, then it terminates after finitely many iterations and returns an incumbent solution with objective value $L^\star = J^\star$. Moreover, if the optional gap-based stopping rule
	\begin{equation}
		U^\star - L^\star \le \epsilon
		\label{eq:gap_stop_rule}
	\end{equation}
	is used, then the returned incumbent is $\epsilon$-optimal, i.e.,
	\begin{equation}
		0 \le J^\star - L^\star \le \epsilon.
		\label{eq:epsilon_optimality}
	\end{equation}
\end{theorem}
\noindent\emph{Proof:} See Appendix~F in the supplemental material.

\section{Experiments}
\label{sec:experiments}

In this section, we evaluate the proposed ARES algorithm. 

\subsection{Experimental Setup}

We represent each workflow as a DAG, where each node corresponds to a service request and each edge captures precedence and context propagation between requests. Nodes with the same functional role are grouped into the same request type. {\color{black}
For each service request type, API evaluations record task--model correctness and token usage. The empirical pass probability is the fraction of samples satisfying the task-specific success criterion: numerical-answer correctness for GSM8K, code-test success for HumanEval, answer-option correctness for WinoGrande and ARC-C, and normalized answer exact match for HotpotQA. Table~\ref{tab:api_fitting_setup} summarizes the API-profiling assets, including the queried models, benchmark datasets, and collected statistics. The task--model profiles used in the simulation are informed by these statistics and include scenario calibration of token size and normalized computational workload.

Computation time is obtained from workload divided by processing throughput, using consistent normalized units, and computation energy uses the specified computation power. Context is propagated recursively from predecessor requests according to~\eqref{eq:context_gravity}, with full context inheritance and average profiles over admissible agents used to determine reference sizes before placement. Table~\ref{tab:comm_param_setup} lists the assumed computation and communication settings used to instantiate the simulated deployment.
}

\begin{table*}[t]
	\centering
	\caption{API-based fitting assets.}
	\label{tab:api_fitting_setup}
	\footnotesize
	\renewcommand{\arraystretch}{1.5}
	\setlength{\tabcolsep}{4pt}
	\begin{tabularx}{\textwidth}{|>{\centering\arraybackslash}m{0.10\textwidth}|X|>{\centering\arraybackslash}m{0.22\textwidth}|>{\centering\arraybackslash}m{0.20\textwidth}|}
		\hline
		\textbf{Tier} & \textbf{Queried models}                                                 & \textbf{Benchmark datasets} & \textbf{Collected statistics} \\
		\hline
		Edge          & \makecell[l]{DeepSeek-R1-Distill-Llama-8B; DeepSeek-R1-Distill-Qwen-7B;                                                               \\ Qwen2.5-7B-Instruct; GPT-OSS-20B} & \multirow{2}{*}{\makecell{GSM8K~\cite{gsm8k}; HumanEval~\cite{humaneval}; \\ WinoGrande~\cite{winogrande}; ARC-C~\cite{arc}; \\HotpotQA~\cite{hotpotqa}}} & \multirow{2}{*}{\makecell{Accuracy-derived $p_{i,a}$; \\ Workload fit $C_i$; \\ Output token statistics $D_{ij}$}} \\
		\cline{1-2}
		Cloud         & \makecell[l]{QwQ-32B; DeepSeek-V3.2; Qwen3-Next-80B-A3B-Instruct;                                                                     \\ Qwen3-235B-A22B; GPT-OSS-120B} & & \\
		\hline
	\end{tabularx}
\end{table*}

We consider two representative workflow scales. The first consists of an 8-node DAG with 5 candidate agents. This setting is sufficiently small to allow exhaustive enumeration and is therefore used to validate ARES against exact references. The second consists of a 12-node DAG with 9 candidate agents. This larger configuration substantially enlarges the scheduling space and serves as the primary testbed for large-scale comparisons and sensitivity analysis.
Unless otherwise specified, ARES respects the admissible assignment set $A_i$, each request is allowed up to two attempts, and each agent can host at most two primary requests. The main performance metric is the true end-to-end workflow success probability $P_{\mathrm{DAG}}$. {\color{black}
Table~\ref{tab:comm_param_setup} summarizes the experimental settings.
}

\begin{table}[t]
\begingroup\color{black}
\centering
\caption{Simulation parameters.}
\label{tab:comm_param_setup}
\footnotesize
\setlength{\tabcolsep}{3pt}
\renewcommand{\arraystretch}{1.12}
\begin{tabularx}{\columnwidth}{@{}>{\raggedright\arraybackslash}X>{\raggedright\arraybackslash}p{0.28\columnwidth}@{}}
    \toprule
    Parameter & Value \\
    \midrule
    Maximum number of executions per request $K_i$ & $2$ \\
    Computation power $P_a^{\mathrm{comp}}$ & $1$ W \\
    Token conversion $\beta$ & $32$ bits/token \\
    Context inheritance factor & $1$ \\
    Primary cross-tier effective rate & $1$ MiB/s \\
    EC / CE retry-migration rate & $20$ MiB/s \\
    Communication-establishment latency $L_{b\to a}$ & $0.1$ s \\
    Edge communication-energy coefficient & $0.11$ J/MiB \\
    Primary-request capacity per agent & $2$ \\
    \bottomrule
  \end{tabularx}
\endgroup
\end{table}

{\color{black}
For comparison, we consider the following baselines:
}
\begin{enumerate}
{\color{black}
\item \textbf{FrugalGPT-inspired.}~\cite{FrugalGPT} This heuristic follows the cost-aware LLM cascade principle, using alternative agents in successive attempts to balance workflow reliability against latency and edge-energy cost.

\item \textbf{DyLAN-inspired.}~\cite{DyLAN} This heuristic follows task-oriented agent selection, choosing agents according to their task-specific capabilities and contributions to successful workflow execution.
}

	\item \textbf{Heterogeneous Earliest Finish Time (HEFT).}~\cite{HEFT-CPOP} HEFT is one of the most widely used list-scheduling algorithms for DAG execution on heterogeneous resources. It is included as a standard latency-oriented baseline, as it explicitly prioritizes early completion under heterogeneous computation capabilities.

	\item \textbf{Min-Min.}~\cite{Min-min} Min-Min iteratively chooses the task--processor pair with the smallest current completion time. Owing to its simplicity and strong empirical performance, it remains a widely adopted baseline in distributed and DAG-style scheduling.

	\item \textbf{Critical Path on a Processor (CPOP).}~\cite{HEFT-CPOP,CPOP2} CPOP emphasizes tasks on the critical path and attempts to preserve an efficient execution order along the DAG. It serves as a representative structure-aware baseline for workflow scheduling.
\end{enumerate}
For the 8-node-DAG/5-agent setting, we additionally report the exhaustive-search solution, which is computationally tractable at this scale and serves as an exact reference.

\subsection{Small-Scale Validation on the 8-Node-DAG/5-Agent Configuration}

\begin{figure}[ht]
\centering
\includegraphics[width=0.98\columnwidth]{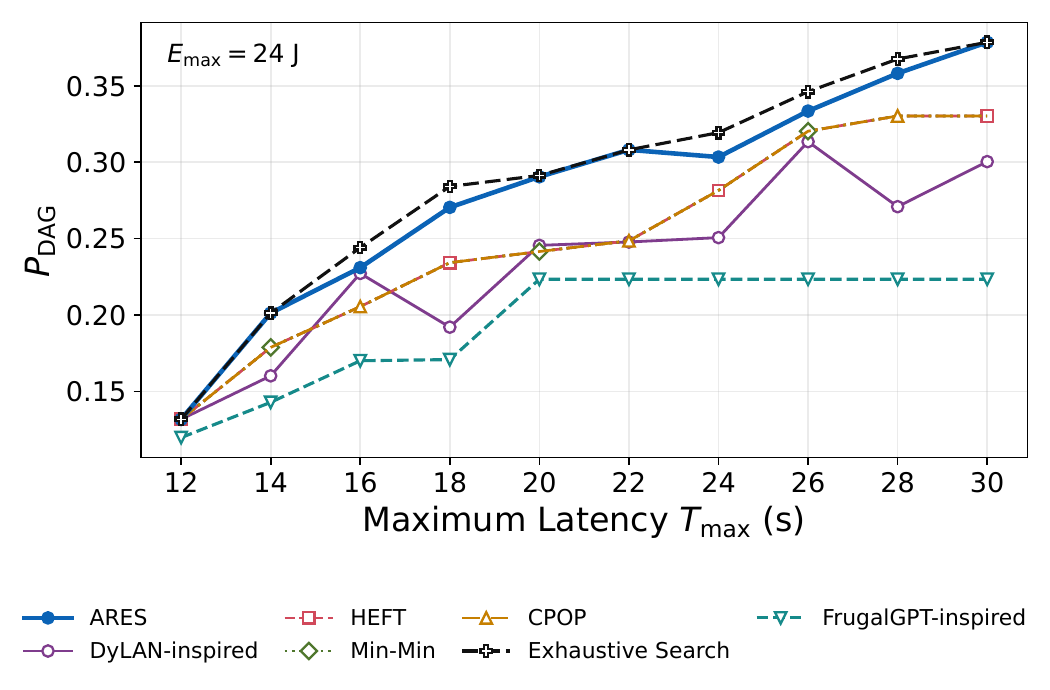}
\caption{\textcolor{black}{End-to-end workflow success probability $P_{\mathrm{DAG}}$ versus the latency budget $T_{\max}$ in the 8-node-DAG/5-agent setting.}}
\label{fig:fixed_e_ptrue}
\end{figure}

\begin{figure}[ht]
	\centering
	\includegraphics[width=0.48\textwidth,trim=0 5pt 0 30pt,clip]{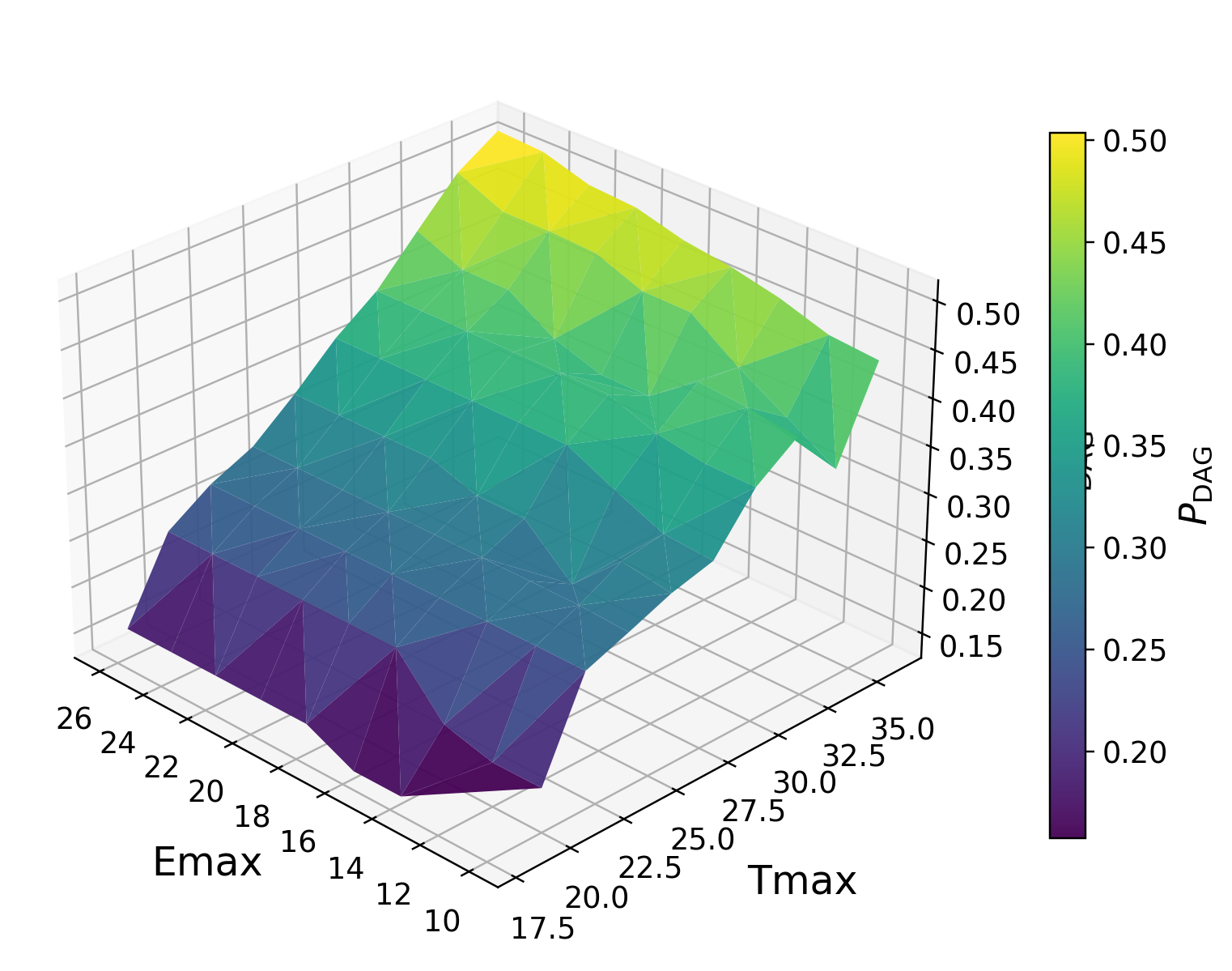}
	\caption{Three-dimensional response surface of $P_{\mathrm{DAG}}$ for ARES over the $(T_{\max},E_{\max})$ budget plane in the 12-node-DAG/9-agent setting.}
	\label{fig:ours_3d_surface}
\end{figure}

{\color{black}
Fig.~\ref{fig:fixed_e_ptrue} plots the original end-to-end workflow success probability $P_{\mathrm{DAG}}$ against the latency budget in the 8-node-DAG/5-agent setting. ARES achieves the highest workflow-success probability among the comparison baselines across the tested budgets, with a mean pointwise relative improvement of 10.67\% over the strongest baseline. It also remains close to exhaustive search, with mean and maximum relative performance losses of 2.17\% and 5.37\%, respectively. ARES jointly allocates agents and retries while accounting for accumulated-context transfer, balancing the benefit of stronger agents against their latency and edge-energy costs.
}

{\color{black}
We evaluate the empirical approximation quality of ARES under the original workflow reliability objective in Table~\ref{tab:approximation_quality}. Part~(a) compares the final ARES schedules with exhaustive search under different latency and edge-energy budgets. Here $P_{\mathrm{BF}}$ and $P_{\mathrm{ARES}}$ are their original workflow-success probabilities, and $\mathrm{Gap}_{P}$ is the relative performance loss of ARES. The results remain close across the evaluated budget settings. The logarithmic utility gives greater marginal weight to requests with smaller cumulative success mass, guiding agent assignments and retry allocation toward workflow reliability bottlenecks under the resource constraints.

Part~(b) evaluates the direct MILP output for different numbers of interpolation intervals $H$. For the MILP assignment $\mathbf{x}_H$, the discrepancy is $\epsilon_{\mathcal F}=\mathcal F(\mathbf{x}_H)-\mathcal F_H(\mathbf{x}_H)$, where $\mathcal F$ is the exact logarithmic surrogate and $\mathcal F_H$ is its piecewise-linear approximation. More intervals reduce the interpolation discrepancy, while the original workflow-success probability remains stable for some latency budgets and varies slightly for others. Some finer grids select a higher exact surrogate value with a lower original probability, since the surrogate and original reliability objectives evaluate assignments differently. The current interpolation setting provides a compact MILP while retaining good workflow reliability in the tested configurations.
}

\begin{table}[t]\begingroup\color{black}

  \centering
  \caption{Original-objective performance and PWL-resolution sensitivity.}
  \label{tab:approximation_quality}
  \footnotesize
  \setlength{\tabcolsep}{5pt}
  \begin{tabular}{@{}rrrr@{}}
    \toprule
    \multicolumn{4}{l}{(a) Final ARES schedules versus exhaustive search} \\
    $(T_{\max},E_{\max})$ & $P_{\mathrm{BF}}$ & $P_{\mathrm{ARES}}$ & $\mathrm{Gap}_{P}$ (\%) \\
    \midrule
    (12, 14) & 0.1230 & 0.1230 & 0.00 \\
    (20, 14) & 0.2913 & 0.2887 & 0.90 \\
    (30, 14) & 0.3701 & 0.3701 & 0.00 \\
    (12, 19) & 0.1318 & 0.1318 & 0.00 \\
    (20, 19) & 0.2913 & 0.2905 & 0.29 \\
    (30, 19) & 0.3761 & 0.3734 & 0.73 \\
    (12, 24) & 0.1318 & 0.1318 & 0.00 \\
    (20, 24) & 0.2913 & 0.2905 & 0.29 \\
    (30, 24) & 0.3784 & 0.3784 & 0.00 \\
    \midrule
    \multicolumn{4}{l}{(b) PWL sensitivity of the direct MILP output} \\
    $H$ & Mean $\epsilon_{\mathcal F}$ & \multicolumn{2}{r}{Mean $\mathrm{Gap}_{P}$ (\%)} \\
    \midrule
    12 & $1.41\times10^{-2}$ & \multicolumn{2}{r}{5.68} \\
    24 & $4.42\times10^{-3}$ & \multicolumn{2}{r}{5.24} \\
    48 & $6.39\times10^{-4}$ & \multicolumn{2}{r}{5.68} \\
    96 & $1.35\times10^{-4}$ & \multicolumn{2}{r}{5.68} \\
    \bottomrule
  \end{tabular}\par
\endgroup\end{table}

\subsection{Large-Scale Analysis on the 12-Node-DAG/9-Agent Configuration}

\begin{table}[t]
	\centering
	\caption{Representative latency utilization $\rho_T = T_{\mathrm{DAG}}/T_{\max}$.}
	\label{tab:latency_utilization_budget_points}
	\footnotesize
	\setlength{\tabcolsep}{6pt}
	\renewcommand{\arraystretch}{1.08}
	\begin{tabular}{|c|c|c|c|c|c|}
		\hline
		\diagbox{$E_{\max}$}{$T_{\max}$} & 20   & 24   & 28   & 32   & 36   \\
		\hline
		10                               & 1.00 & 0.97 & 1.00 & 1.00 & 0.98 \\
		\hline
		14                               & 1.00 & 0.98 & 1.00 & 0.99 & 0.99 \\
		\hline
		18                               & 0.99 & 0.98 & 0.99 & 1.00 & 1.00 \\
		\hline
		22                               & 0.99 & 0.98 & 0.99 & 1.00 & 1.00 \\
		\hline
		26                               & 0.99 & 0.98 & 0.99 & 0.99 & 1.00 \\
		\hline
	\end{tabular}
\end{table}

\begin{table}[t]
	\centering
	\caption{Representative energy utilization $\rho_E = E_{\mathrm{tot}}/E_{\max}$.}
	\label{tab:energy_utilization_budget_points}
	\footnotesize
	\setlength{\tabcolsep}{6pt}
	\renewcommand{\arraystretch}{1.08}
	\begin{tabular}{|c|c|c|c|c|c|}
		\hline
		\diagbox{$E_{\max}$}{$T_{\max}$} & 20   & 24   & 28   & 32   & 36   \\
		\hline
		10                               & 0.99 & 0.99 & 0.98 & 0.99 & 0.98 \\
		\hline
		14                               & 0.98 & 0.89 & 0.96 & 0.98 & 0.99 \\
		\hline
		18                               & 0.87 & 0.70 & 0.93 & 0.94 & 0.96 \\
		\hline
		22                               & 0.71 & 0.57 & 0.76 & 0.98 & 0.98 \\
		\hline
		26                               & 0.60 & 0.48 & 0.64 & 0.98 & 0.98 \\
		\hline
	\end{tabular}
\end{table}

We then enlarge the workflow to 12 DAG nodes and 9 candidate agents to examine the behavior of ARES in a substantially larger search space.

Fig.~\ref{fig:ours_3d_surface} shows the end-to-end workflow success probability $P_{\mathrm{DAG}}$ achieved by ARES over the $(T_{\max},E_{\max})$ budget plane in the 12-node-DAG/9-agent setting. The surface indicates that workflow reliability improves as either the latency budget or the edge-energy budget is relaxed, but the response is clearly non-uniform across the budget plane. In particular, the surface is steeper in the tight-budget regime and gradually flattens in the loose-budget regime, indicating that additional budget is converted into reliability more effectively when the system remains strongly constrained, whereas the marginal gain decreases once the main bottlenecks have been released. The figure also suggests that the latency budget plays a more influential role over much of the tested region, since increasing the energy budget alone yields only limited improvement when the latency constraint remains tight. Overall, this large-scale result complements the small-scale validation by showing that the same optimization logic continues to produce a structured and effective budget response after the workflow and agent space are substantially enlarged.

This observation is corroborated by Tables~\ref{tab:latency_utilization_budget_points} and \ref{tab:energy_utilization_budget_points}. Table~\ref{tab:latency_utilization_budget_points} reports the latency utilization $\rho_T$, while Table~\ref{tab:energy_utilization_budget_points} reports the edge-energy utilization $\rho_E$. A clear pattern emerges: the latency utilization stays close to saturation across the sampled region, whereas the energy utilization shows more noticeable slack once the energy budget becomes looser. Hence, the latency budget is more consistently active than the edge-energy budget, explaining why the surface in Fig.~\ref{fig:ours_3d_surface} responds more strongly to latency relaxation than to energy relaxation.

\begin{figure}[t]
    \centering
    \includegraphics[width=0.95\linewidth]{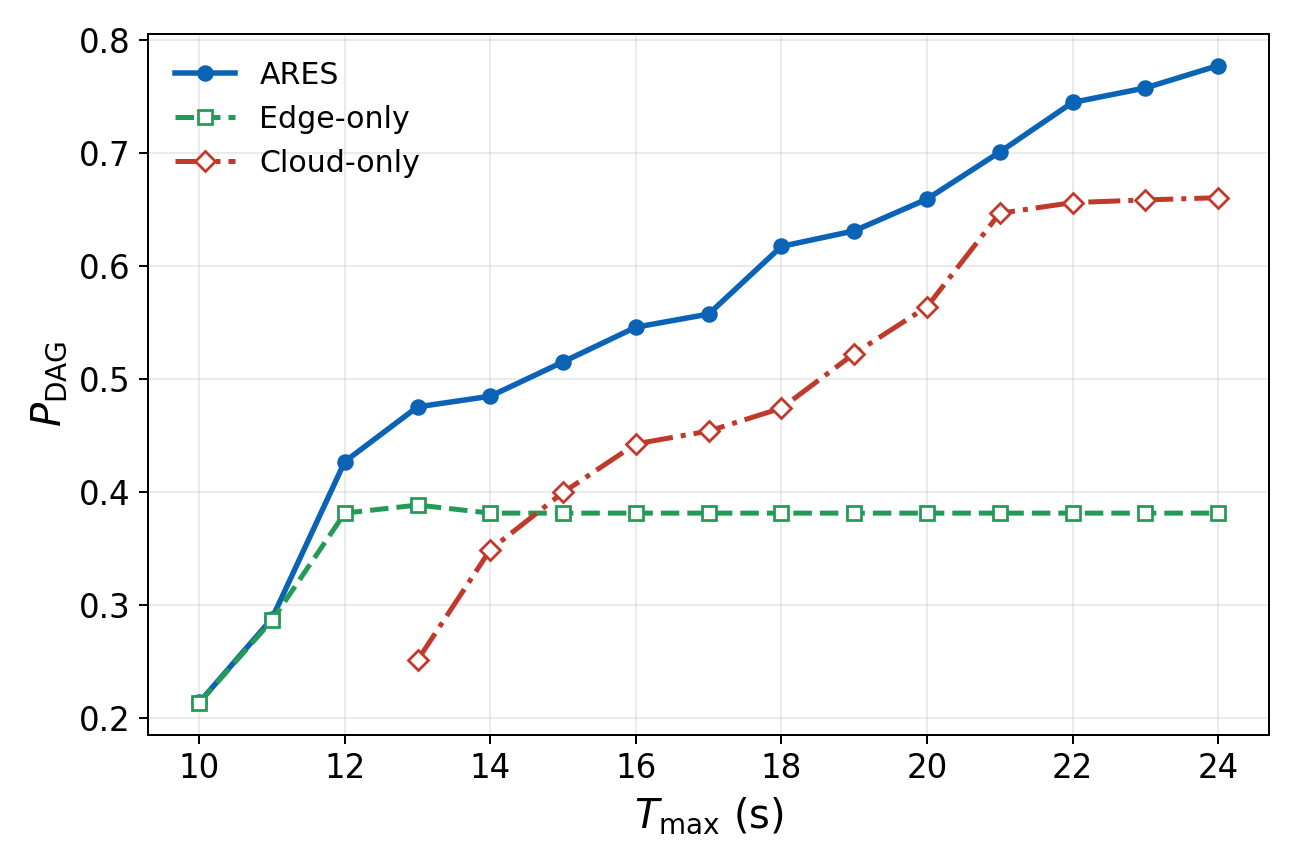}
    \caption{Ablation study on edge--cloud cooperation.}
    \label{fig:deployment_ablation}
\end{figure}

To further verify the benefit of edge--cloud cooperative execution, Fig.~\ref{fig:deployment_ablation} compares ARES with two restricted deployment modes, i.e., edge-only and cloud-only execution. ARES consistently achieves the highest $P_{\mathrm{DAG}}$ across all latency budgets, demonstrating that reliability improvement cannot be obtained by relying on either tier alone. Edge-only execution performs reasonably under tight latency budgets but quickly saturates because of limited edge-side model capability, whereas cloud-only execution benefits from stronger models only when the latency constraint becomes sufficiently loose. In contrast, ARES adaptively assigns latency-sensitive requests to the edge and capability-demanding requests to the cloud, thereby combining local responsiveness with cloud-side reliability. This result confirms the necessity of edge--cloud orchestration for agentic workflows.

\begin{figure}[ht]
	\centering
	\includegraphics[width=0.48\textwidth]{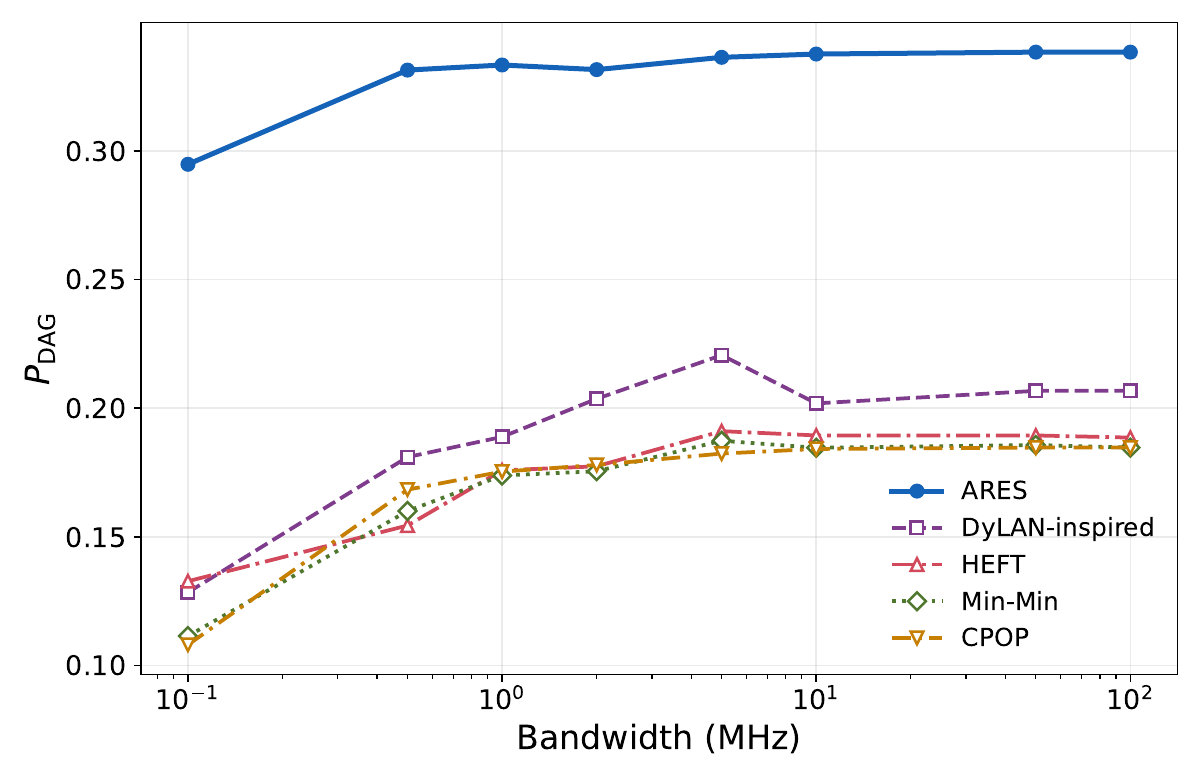}
	\caption{\textcolor{black}{Average $P_{\mathrm{DAG}}$ versus bandwidth $B$ for ARES and the heuristic baselines.}}
	\label{fig:ptrue_vs_bw}
\end{figure}

\begin{figure}[ht]
	\centering
	\includegraphics[width=0.48\textwidth]{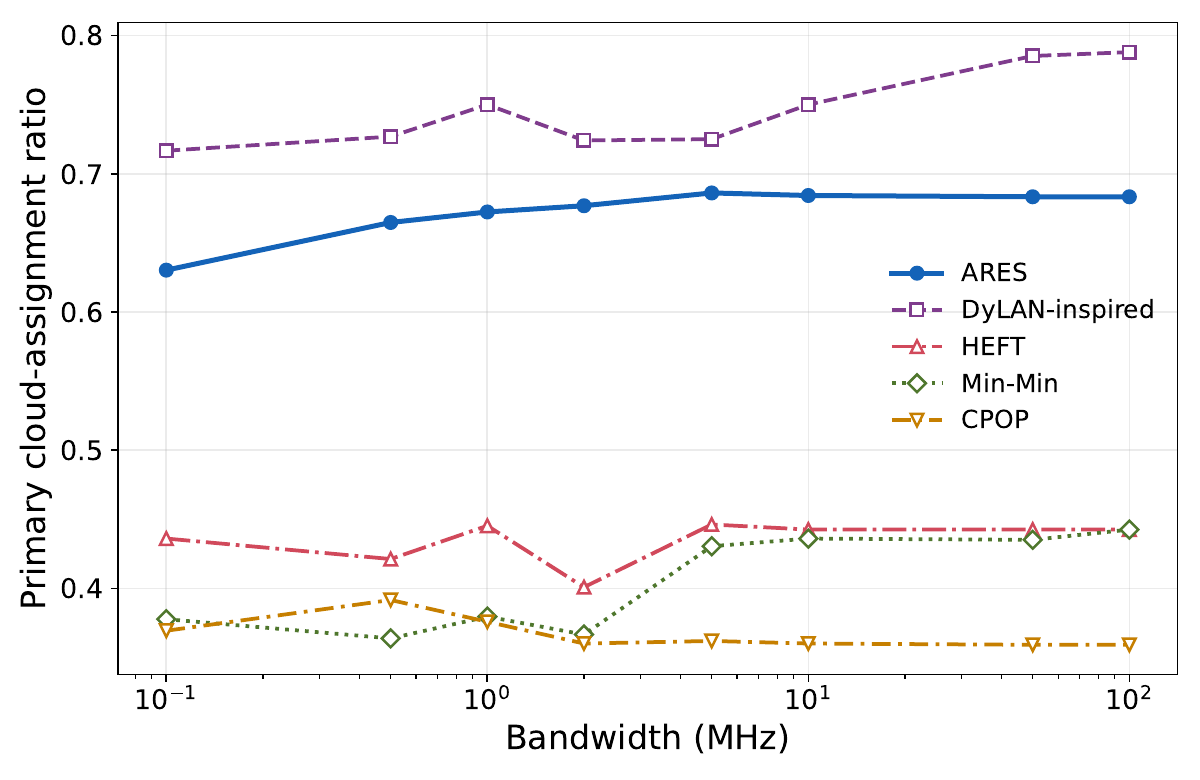}
	\caption{\textcolor{black}{Average primary cloud-assignment ratio versus bandwidth $B$ for ARES and the heuristic baselines.}}
	\label{fig:cloudratio_vs_bw}
\end{figure}

\begin{figure}[ht]
	\centering
	\includegraphics[width=0.98\columnwidth]{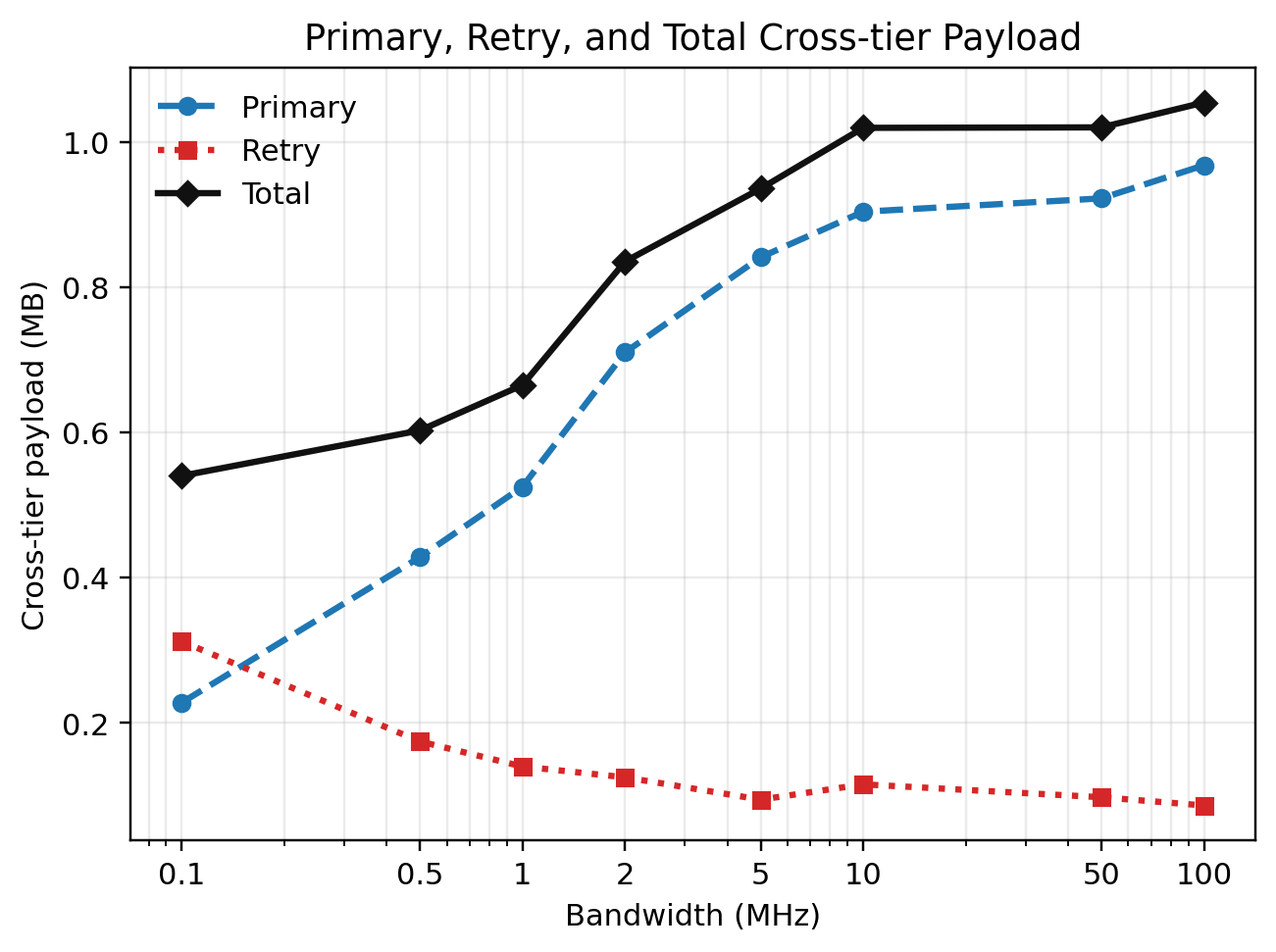}
	\caption{Average primary, retry, and total cross-tier payload versus bandwidth $B$ for ARES.}
	\label{fig:cross_tier_burden_vs_bw}
\end{figure}

To examine how communication bandwidth affects scheduling performance, we fix the remaining experimental settings and vary only the available bandwidth. Fig.~\ref{fig:ptrue_vs_bw} reports the resulting end-to-end workflow success probability $P_{\mathrm{DAG}}$ for ARES and the heuristic baselines. ARES consistently achieves the highest reliability over the entire bandwidth range. More importantly, its performance exhibits a clear staged behavior: reliability improves substantially when bandwidth increases from a very limited level to a moderate level, but changes only slightly once bandwidth becomes sufficiently large. This pattern indicates that bandwidth matters most when communication is still a dominant bottleneck; after that bottleneck has been largely relieved, further bandwidth increase contributes only limited additional gain. By contrast, the heuristic baselines remain at noticeably lower reliability levels throughout, showing that they are less effective in translating improved communication conditions into workflow-level success probability.

To better understand the source of the reliability improvement, Fig.~\ref{fig:cloudratio_vs_bw} reports the primary cloud-assignment ratio, i.e., the fraction of requests whose primary execution site is a cloud-side agent. For ARES, this ratio increases from the low-bandwidth regime to the moderate-bandwidth regime and then gradually saturates, closely tracking the reliability trend in Fig.~\ref{fig:ptrue_vs_bw}. This indicates that the gain from larger bandwidth is mainly structural: additional bandwidth allows the scheduler to place more primary requests on stronger cloud agents while satisfying the latency and energy budgets. Several baselines exhibit either weakly varying or consistently high cloud usage while achieving lower reliability, showing that cloud participation becomes effective when combined with communication- and energy-aware request placement. Taken together, Figs.~\ref{fig:ptrue_vs_bw} and \ref{fig:cloudratio_vs_bw} show that communication quality matters primarily because it enables a more effective edge--cloud assignment pattern.

Fig.~\ref{fig:cross_tier_burden_vs_bw} further supports this view by jointly reporting the primary, retry, and total cross-tier payload. As bandwidth increases, the primary payload rises steadily and becomes the dominant component of the total burden, whereas the retry-related payload drops sharply from the very low-bandwidth regime and remains much smaller thereafter. The increase in total cross-tier payload from low to moderate bandwidth is mainly driven by planned primary edge--cloud cooperation, with retry-induced inter-tier movement contributing a smaller share after the low-bandwidth regime. At higher bandwidth, the total burden gradually saturates as the preferred edge--cloud placement pattern stabilizes. Overall, larger bandwidth should be understood as reducing per-transfer delay and enabling a structural shift from reactive retry-related movement to proactive primary cross-tier allocation.

\begin{figure}[ht]
	\centering
	\includegraphics[width=0.48\textwidth]{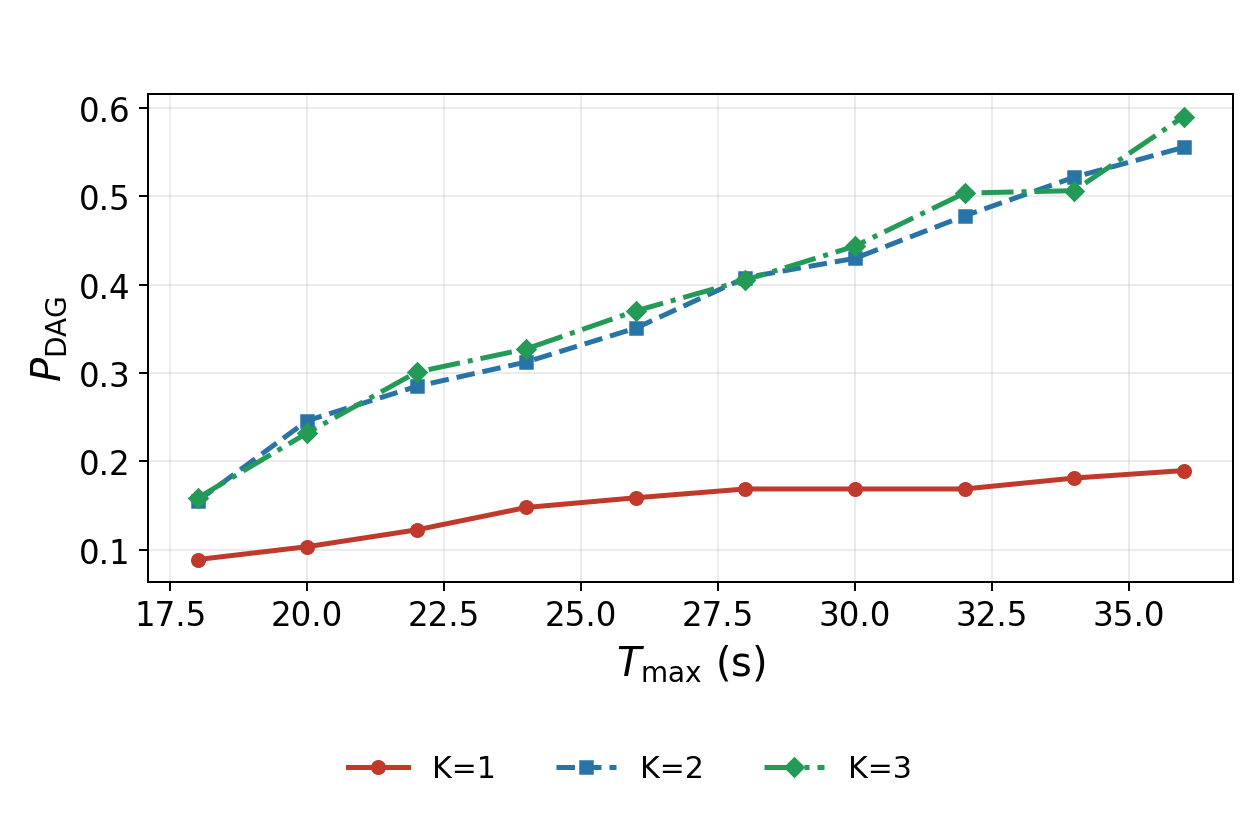}
	\caption{$P_{\mathrm{DAG}}$ under different retry budgets, where $K$ denotes the maximum number of execution attempts per request.}
	\label{fig:retry_budget}
\end{figure}

To evaluate the effect of retry depth in the larger workflow setting, Fig.~\ref{fig:retry_budget} compares the end-to-end workflow success probability $P_{\mathrm{DAG}}$ under different limits on the total number of execution attempts per request in the 12-node-DAG/9-agent configuration. Here, $K_i=1$ denotes no retry, $K_i=2$ allows one retry, and $K_i=3$ allows two retries. The figure shows that increasing the retry budget from $K_i=1$ to $K_i=2$ yields a substantial improvement in workflow reliability across the tested latency range, indicating that a single retry already captures the dominant benefit of multi-attempt scheduling. Increasing the retry budget further from $K_i=2$ to $K_i=3$ provides a limited additional gain, and the improvement becomes more budget-dependent. In relatively looser budget regimes, the extra attempt can still bring visible benefits, while under tighter constraints it often consumes additional latency and energy with a smaller increase in workflow-level success probability. Overall, the figure suggests that one retry is the key step in improving reliability, while deeper retry budgets exhibit diminishing marginal returns and mainly act as a budget-conditioned refinement.

\section{Conclusion}

This paper has introduced a framework for agentic edge--cloud cooperation, which enables reliability-oriented orchestration of DAG-structured workflows under latency and energy constraints. We have formulated the workflow scheduling problem by jointly considering heterogeneous agent capabilities, communication-aware context propagation, and multi-attempt execution. To solve this problem, we developed ARES, a scheduling method that optimizes a reliability surrogate while being evaluated against the true end-to-end workflow success probability. Experimental results have demonstrated that ARES consistently outperforms representative DAG scheduling heuristics, remains close to exact-search references in small-scale settings, and exhibits a structured and effective response to budget variation, communication bandwidth, and retry depth in larger-scale settings. Main conclusions are summarized as follows:

\begin{enumerate}
    \item ARES consistently outperforms classical heuristic schedulers, achieving an average improvement of at least 50\% in workflow reliability over the strongest baseline in large-scale instances, while exact-search validation in small-scale instances confirms that ARES approaches the optimal scheduling performance.

    \item The latency budget plays a dominant role over the tested regime, while bandwidth mainly contributes by enabling more service requests to be viably offloaded to the cloud without violating latency constraints.

    \item Microservice re-execution is a key mechanism for improving end-to-end workflow success, but its benefit exhibits diminishing returns. Within our evaluated scenarios, configuring a single re-execution provides the most substantial marginal improvement, whereas deeper retry budgets mainly yield budget-dependent refinements.
\end{enumerate}


\IEEEtriggeratref{5}
\IEEEtriggercmd{\balance}


\begin{thebibliography}{99}
\setlength{\itemsep}{-0.35ex}
\setlength{\parsep}{0pt}

\bibitem{Xi2025}
	Z. Xi, W. Chen, X. Guo, W. He, Y. Ding, B. Hong, M. Zhang, J. Wang, S. Jin, E. Zhou, R. Zheng, X. Fan, X. Wang, L. Xiong, Y. Zhou, W. Wang, C. Jiang, Y. Zou, X. Liu, Z. Yin, S. Dou, R. Weng, W. Qin, Y. Zheng, X. Qiu, X. Huang, Q. Zhang, and T. Gui, ``The rise and potential of large language model based agents: A survey,'' \emph{Sci. China Inf. Sci.}, vol. 68, no. 2, Art. no. 121101, Feb. 2025.

\bibitem{Xu2024b}
	Z. Xu, K. Wu, J. Wen, J. Li, N. Liu, Z. Che, and J. Tang, ``A survey on robotics with foundation models: Toward embodied AI,'' \emph{arXiv preprint arXiv:2402.02385}, 2024.

\bibitem{Baidya2024}
	T. Baidya and S. Moh, ``Comprehensive survey on resource allocation for edge-computing-enabled metaverse,'' \emph{Comput. Sci. Rev.}, vol. 54, p. 100680, Nov. 2024.

\bibitem{Xu2024c}
	M. Xu, D. Niyato, J. Kang, Z. Xiong, S. Mao, Z. Han, D. I. Kim, and K. B. Letaief, ``When large language model agents meet 6G networks: Perception, grounding, and alignment,'' \emph{IEEE Wireless Commun.}, vol. 31, no. 6, pp. 63--71, Dec. 2024.

\bibitem{AgenticSurvey}
	A. Plaat, M. van Duijn, N. van Stein, M. Preuss, P. van der Putten, and K. J. Batenburg, ``Agentic large language models, A survey,'' \emph{J. Artif. Intell. Res.}, vol. 84, Art. no. 29, Dec. 2025.

\bibitem{ReAcT}
	S. Yao, J. Zhao, D. Yu, N. Du, I. Shafran, K. R. Narasimhan, and Y. Cao, ``ReAct: Synergizing reasoning and acting in language models,'' in \emph{Proc. Int. Conf. Learn. Representations (ICLR)}, Kigali, Rwanda, May 2023.

\bibitem{ToolFormer}
	T. Schick, J. Dwivedi-Yu, R. Dess\`i, R. Raileanu, M. Lomeli, E. Hambro, L. Zettlemoyer, N. Cancedda, and T. Scialom, ``Toolformer: Language models can teach themselves to use tools,'' in \emph{Proc. Adv. Neural Inf. Process. Syst. (NeurIPS)}, New Orleans, LA, USA, pp. 68539--68551, Dec. 2023.

\bibitem{Xu2024}
	M. Xu, H. Du, D. Niyato, J. Kang, Z. Xiong, S. Mao, Z. Han, A. Jamalipour, D. I. Kim, X. S. Shen, and H. V. Poor, ``Unleashing the power of edge-cloud generative AI in mobile networks: A survey of AIGC services,'' \emph{IEEE Commun. Surveys Tuts.}, vol. 26, no. 2, pp. 1127--1170, 2nd Quart., 2024.

\bibitem{Zhang2024}
	S. Zhang, Q. Liu, K. Chen, B. Di, H. Zhang, W. Yang, D. Niyato, Z. Han, and H. V. Poor, ``Large models for aerial edges: An edge-cloud model evolution and communication paradigm,'' \emph{IEEE J. Sel. Areas Commun.}, vol. 43, no. 1, pp. 21--35, Jan. 2025.

\bibitem{Cheng2026}
	L. Cheng, S. Zhang, H. Zhang, Q. Liu, B. Di, D. Niyato, and L. Song, ``Large-small model collaboration in mobile edge networks with heterogeneous computational resources,'' \emph{IEEE J. Sel. Areas Commun.}, vol. 44, pp. 2733--2749, Jan. 2026.

\bibitem{Yao2023EdgeCloud}
	J. Yao, S. Zhang, Y. Yao, F. Wang, J. Ma, J. Zhang, Y. Chu, L. Ji, K. Jia, T. Shen, A. Wu, F. Zhang, Z. Tan, K. Kuang, C. Wu, F. Wu, J. Zhou, and H. Yang, ``Edge-cloud polarization and collaboration: A comprehensive survey for AI,'' \emph{IEEE Trans. Knowl. Data Eng.}, vol. 35, no. 7, pp. 6866--6886, Jul. 2023.


\bibitem{Qu2025}
	G. Qu, Q. Chen, W. Wei, Z. Lin, X. Chen, and K. Huang, ``Mobile edge intelligence for large language models: A contemporary survey,'' \emph{IEEE Commun. Surveys Tuts.}, vol. 27, no. 6, pp. 3820--3860, Dec. 2025.

\bibitem{Pang2025}
	X. Pang, L. Liu, Y. Zhang, Z. Chen, Z. Ding, D. Cheng, and X. Zhou, ``Featherlight stateful WebAssembly for serverless inference workflows,'' \emph{IEEE Trans. Parallel Distrib. Syst.}, vol. 36, no. 8, pp. 1651--1665, Aug. 2025.


\bibitem{Llumnix}
	B. Sun, Z. Huang, H. Zhao, W. Xiao, X. Zhang, Y. Li, and W. Lin, ``Llumnix: Dynamic scheduling for large language model serving,'' in \emph{Proc. USENIX Symp. Operating Systems Design and Implementation (OSDI)}, Santa Clara, CA, USA, pp. 173--191, Jul. 2024.

\bibitem{Sapkota2026}
	N.~Wadlom, J.~Shen, and Y.~Lu, ``Efficient {LLM} serving for agentic workflows: A data systems perspective,'' \emph{arXiv preprint arXiv:2603.16104}, 2026.

\bibitem{Zhang2025}
	Z. Zhang, Q. Dai, X. Bo, C. Ma, R. Li, X. Chen, J. Zhu, Z. Dong,
	and J.-R. Wen, ``A survey on the memory mechanism of large language model-based agents,'' \emph{ACM Trans. Inf. Syst.}, vol. 43, no. 6, Art. no. 155, pp. 1--47, Sep. 2025.


\bibitem{He2024}
	Y. He, J. Fang, F. R. Yu, and V. C. Leung, ``Large language models (LLMs) inference offloading and resource allocation in cloud-edge computing: An active inference approach,'' \emph{IEEE Trans. Mobile Comput.}, vol. 23, no. 12, pp. 11253--11264, Dec. 2024.

\bibitem{Li2023}
	G. Li, H. Tan, L. Liu, H. Zhou, S. H.-C. Jiang, Z. Han, X.-Y. Li, and G. Chen, ``DAG scheduling in mobile edge computing,'' \emph{ACM Trans. Sens. Netw.}, vol. 20, no. 1, Art. no. 12, Jan. 2024.

\bibitem{Zhu2024WorkflowEC}
	K. Zhu, Z. Zhang, S. Zeadally, and F. Sun, ``Learning to optimize workflow scheduling for an edge-cloud computing environment,'' \emph{IEEE Trans. Cloud Comput.}, vol. 12, no. 3, pp. 897--912, Jul. 2024.

\bibitem{Zeydan2022}
	E. Zeydan, J. Mangues-Bafalluy, and Y. Turk, ``Intelligent service orchestration in edge cloud networks,'' \emph{IEEE Netw.}, vol. 35, no. 6, pp. 126--132, Dec. 2021.

\bibitem{Shao2025}
	S. Shao, L. Cheng, K. Chen, Q. Liu, S. Zhang, H. Zhang, and L. Song, ``CollaboRadio: A hybrid device-edge-cloud collaboration paradigm for fine-grained radio map construction,'' \emph{IEEE Trans. Mobile Comput.}, vol. 25, no. 1, pp. 599--613, Jan. 2026.

\bibitem{Yu2024}
	X. Yu, S. Zhang, H. Zhang, and L. Song, ``Model collaboration at network edge: Feature-large models for real-time IoT communications,'' \emph{IEEE Internet Things J.}, vol. 12, no. 10, pp. 13259--13272, May 2025.

\addtolength{\itemsep}{0.535pt}
\bibitem{ServerlessLLM}
	Y. Fu, L. Xue, Y. Huang, A.-O. Brabete, D. Ustiugov, Y. Patel, and L. Mai, ``ServerlessLLM: Low-latency serverless inference for large language models,'' in \emph{Proc. USENIX Symp. Operating Systems Design and Implementation (OSDI)}, Santa Clara, CA, USA, pp. 135--153, Jul. 2024.

\bibitem{Wei2025}
	X. Wei, F. Lu, Z. Huang, R. Chen, M. Wu, and H. Chen, ``Towards serialization/deserialization-free state transfer in serverless workflows,'' \emph{ACM Trans. Comput. Syst.}, vol. 43, no. 4, pp. 1--32, Nov. 2025.

\bibitem{Lin2024}
	C. Lin, Z. Han, C. Zhang, Y. Yang, F. Yang, C. Chen, and L. Qiu, ``Parrot: Efficient serving of LLM-based applications with semantic variable,'' in \emph{Proc. USENIX Symp. Operating Systems Design and Implementation (OSDI)}, Santa Clara, CA, USA, pp. 929--945, Jul. 2024.


\bibitem{Wu2024}
	B. Wu, S. Liu, Y. Zhong, P. Sun, X. Liu, and X. Jin, ``LoongServe: Efficiently serving long-context large language models with elastic sequence parallelism,'' in \emph{Proc. ACM SIGOPS Symp. Operating Systems Principles (SOSP)}, Austin, TX, USA, pp. 640--654, Nov. 2024.

\bibitem{Kwon2023}
	W. Kwon, Z. Li, S. Zhuang, Y. Sheng, L. Zheng, C. H. Yu, J. E. Gonzalez, H. Zhang, and I. Stoica, ``Efficient memory management for large language model serving with PagedAttention,'' in \emph{Proc. ACM SIGOPS Symp. Operating Systems Principles (SOSP)}, Koblenz, Germany, pp. 611--626, Oct. 2023.

\bibitem{Dao2022}
	T. Dao, D. Y. Fu, S. Ermon, A. Rudra, and C. R\'e, ``FlashAttention: Fast and memory-efficient exact attention with IO-awareness,'' in \emph{Proc. Adv. Neural Inf. Process. Syst. (NeurIPS)}, New Orleans, LA, USA, pp. 16344--16359, Dec. 2022.

\bibitem{Yu2022}
	G.-I. Yu, J. S. Jeong, G.-W. Kim, S. Kim, and B.-G. Chun, ``Orca: A distributed serving system for transformer-based generative models,'' in \emph{Proc. USENIX Symp. Operating Systems Design and Implementation (OSDI)}, Carlsbad, CA, USA, pp. 521--538, Jul. 2022.

\bibitem{Liu2024}
	Y. Liu, H. Li, Y. Cheng, S. Ray, Y. Huang, Q. Zhang, K. Du, J. Yao, S. Lu, G. Ananthanarayanan, M. Maire, H. Hoffmann, A. Holtzman, and J. Jiang, ``CacheGen: KV cache compression and streaming for fast large language model serving,'' in \emph{Proc. ACM SIGCOMM Conf.}, Sydney, Australia, pp. 38--56, Aug. 2024.

\bibitem{Ambrosio2010}
	C. D'Ambrosio, A. Lodi, and S. Martello, ``Piecewise linear approximation of functions of two variables in MILP models,'' \emph{Oper. Res. Lett.}, vol. 38, no. 1, pp. 39--46, 2010.

\bibitem{McCormick1976}
	G. P. McCormick, ``Computability of global solutions to factorable nonconvex programs: Part I---Convex underestimating problems,'' \emph{Math. Program.}, vol. 10, no. 1, pp. 147--175, 1976.

\bibitem{gsm8k}
	K. Cobbe, V. Kosaraju, M. Bavarian, M. Chen, H. Jun, L. Kaiser,
	M. Plappert, J. Tworek, J. Hilton, R. Nakano, C. Hesse, and J. Schulman,
	``Training verifiers to solve math word problems,''
	arXiv preprint arXiv:2110.14168, 2021.

\bibitem{humaneval}
	M. Chen, J. Tworek, H. Jun, Q. Yuan, H. P. de Oliveira Pinto,
	J. Kaplan, H. Edwards, Y. Burda, N. Joseph, G. Brockman, et al.,
	``Evaluating large language models trained on code,''
	arXiv preprint arXiv:2107.03374, 2021.

\bibitem{winogrande}
	K. Sakaguchi, R. Le Bras, C. Bhagavatula, and Y. Choi,
	``WinoGrande: An adversarial Winograd Schema Challenge at scale,''
	in \emph{Proc. AAAI Conf. Artif. Intell.}, vol. 34, no. 5,
	pp. 8732--8740, 2020.

\bibitem{arc}
	P. Clark, I. Cowhey, O. Etzioni, T. Khot, A. Sabharwal,
	C. Schoenick, and O. Tafjord,
	``Think you have solved question answering? Try ARC, the AI2 Reasoning Challenge,''
	arXiv preprint arXiv:1803.05457, 2018.

\bibitem{hotpotqa}
	Z. Yang, P. Qi, S. Zhang, Y. Bengio, W. W. Cohen,
	R. Salakhutdinov, and C. D. Manning,
	``HotpotQA: A dataset for diverse, explainable multi-hop question answering,''
	in \emph{Proc. Conf. Empirical Methods Natural Language Processing},
	pp. 2369--2380, 2018.

{\color{black}
\bibitem{FrugalGPT}
L. Chen, M. Zaharia, and J. Zou, ``FrugalGPT: How to use large language models while reducing cost and improving performance,'' \emph{Trans. Mach. Learn. Res.}, Dec. 2024.
}

{\color{black}
\bibitem{DyLAN}
Z. Liu, Y. Zhang, P. Li, Y. Liu, and D. Yang, ``A dynamic LLM-powered agent network for task-oriented agent collaboration,'' in \emph{Proc. Conf. Language Modeling (COLM)}, Philadelphia, PA, USA, Oct. 2024.
}

\bibitem{HEFT-CPOP}
	H. Topcuoglu, S. Hariri, and M.-Y. Wu, ``Performance-effective and low-complexity task scheduling for heterogeneous computing,'' \emph{IEEE Trans. Parallel Distrib. Syst.}, vol. 13, no. 3, pp. 260--274, Mar. 2002.


\bibitem{Min-min}
	M. Maheswaran, S. Ali, H. J. Siegel, D. Hensgen, and R. F. Freund, ``Dynamic mapping of a class of independent tasks onto heterogeneous computing systems,'' \emph{J. Parallel Distrib. Comput.}, vol. 59, no. 2, pp. 107--131, Nov. 1999.


\bibitem{CPOP2}
	G. Cui, W. Zhang, W. Xu, and H. Bao, ``Efficient workflow scheduling using an improved multi-objective memetic algorithm in cloud-edge-end collaborative framework,'' \emph{Sci. Rep.}, vol. 15, no. 1, Art. no. 29754, Aug. 2025.

\end{thebibliography}
\end{document}